*To be submitted*

# Evolutionary Search Beyond the Training Distribution: The Role of Genotype Spaces on Discovering Optimal Processing Histories

Sergei V. Kalinin[1,2], Richard Yu Liu[3], and Aditya Raghavan[1]

[1] Department of Materials Science and Engineering, University of Tennessee, Knoxville, TN 37996, USA
[2] Department of Electrical Engineering and Computer Science, University of Tennessee, Knoxville, TN 37996, USA
[3] Department of Physics, Northeastern University, Burlington, MA 01803, USA

Correspondence: Sergei V. Kalinin (sergei2@utk.edu)

## Abstract

Machine learning has expanded our ability to identify new classes of materials, predict their properties, and propose new synthesis and processing routes. Scientific discovery, however, also requires finding useful structures, processing routes, and physical responses that are not represented in the observations available at the outset. Here we introduce a likelihood–operations–reward (LOR) framework that distinguishes the candidate spaces defined by learned distributions, the structures and processes accessible through operations, and the functional targets or labels that guide their evaluation. Reward directs the search toward useful outcomes but is not itself a source of structural novelty. A trained generator proposes from a learned candidate distribution, whereas genetic mutation and recombination can construct controls outside the initial observed set. The genotype space and its operations determine how the search can explore beyond those examples. We illustrate this with FerroSim, a disordered ferroic lattice in which time-dependent electric fields produce history-dependent polarization textures, and define evolutionary search in six genotype spaces: Legendre, Fourier and B-spline coefficients, adaptive piecewise-linear segments, programs of elementary field operations, and the directly sampled waveform. In the executed modal comparisons, genetic and quality-diversity searches reach higher-turn controls, whereas the tested GFlowNet and guided-diffusion variants find their best rewards at low complexity. Across spaces, the unconstrained sampled waveform reaches the highest terminal polarization curl on every disorder realization. A single smooth field pulse captures nearly all of the improvement over the zero-field state, whereas the complexity of the improvement beyond this point depends on the genotype space. Reward–complexity analysis complements verified departure from the initial observations by assessing the functionality and simplicity of newly constructed processing histories.

# 1. Introduction

Machine learning (ML) has increasingly become an integral component of materials discovery, from property prediction and high-throughput screening to generative design and closed-loop experimentation. The combination of large computational datasets, novel network architectures, and active learning has substantially expanded the set of candidate inorganic structures considered for stability screening [1]. Generative approaches such as MatterGen directly propose inorganic crystal structures under composition and property constraints, with subsequent computational and, in selected cases, experimental validation [2]. Autonomous laboratories couple candidate selection to physical synthesis and characterization, making the consequences of proposed interventions accessible to an iterative discovery process [3, 4, 5]. However, an important distinction between ML for prediction and ML for discovery is that the former is conventionally assessed on its ability to reproduce or generalize relationships learned from observations, whereas the latter is often motivated by the search for useful outcomes that lie beyond the examples available at the start of the study. The question of how ML systems depart from their initial data distributions is therefore central to the development of scientific discovery algorithms.

Different research communities approach this question using complementary definitions of novelty and generalization. Out-of-distribution (OOD) prediction benchmarks assess performance under specified distribution shifts [6, 7], while compositional generalization studies deliberately withhold combinations of familiar factors or rules [8, 9, 10]. In generative molecular and materials design, novelty is frequently defined by the absence of an equivalent structure from a reference inventory and validity, uniqueness, and property attainment are evaluated separately [11, 12, 13, 14, 2]. Evolutionary computation generates candidates through explicit variation and selection, whereas novelty search and quality-diversity algorithms deliberately reward behavioral exploration or preserve high-quality representatives across a descriptor space [15, 16]. The combination of generative models with evolutionary program search and an independent evaluator has also enabled verifiable mathematical discoveries such as FunSearch [17]. In physical science, the exploration of reaction space by an ML-controlled synthesis robot followed by experimental investigation illustrates how new knowledge can arise from actions and their measured outcomes, not merely from the generation of candidate structures [18]. These approaches are complementary, but success according to one definition of novelty does not necessarily imply success according to another (Supplementary Table S1).

A useful definition of scientific novelty must address three questions: which candidates a learned model is likely to propose, which candidates can be reached through the available operations, and which resulting outcomes have scientific or functional value. A candidate can be statistically unfamiliar yet physically invalid, readily constructible yet functionally indistinguishable from earlier examples, or familiar in its description but unexpected in its response. The same three roles appear in every discovery problem. For molecules, they are a model of chemically plausible structures, the reactions or edits by which a structure can be built or modified, and the property that is measured or computed. For microstructures, they are a statistical description of the observed morphologies, the thermal or mechanical treatments that transform one morphology into another, and the resulting mechanical or functional response. For processing, they are the family of familiar protocols, the permitted changes to a time-ordered sequence of interventions, and the physical outcome of the complete history. We organize those roles through a likelihood–operations–reward (LOR) framework under a fixed scientific knowledge framework, and use it to define accessible and useful novelty.

We examine these questions using time-dependent electric-field processing of a disordered ferroic lattice. Earlier work [19] introduced virtual process embeddings, in which a variational autoencoder (VAE) was trained on a family of human-specified waveforms and Bayesian optimization was performed within the resulting latent space. This enabled exploration of processing histories that generate high terminal functionality, but confined the search to the waveform family represented by the decoder. A subsequent study [20] replaced the decoder with genetic algorithm (GA) candidate generation guided by deep kernel learning (DKL), allowing proposals beyond the previously trained decoder family. Instead of sampling only from a previously trained decoder, genetic search directly modifies a control representation through mutation and recombination, producing processing histories beyond the initial observed waveform set. Because the genotype can be defined in different spaces, such as basis coefficients, piecewise-linear structure, programs of field operations, or the sampled waveform itself, the same evolutionary principle yields different routes to controls absent from the initial observations. We compare these spaces, together with learned generative proposals, using a common physical evaluator, and analyze the reward and the complexity of the controls they discover. The emphasis is on how the space in which search is defined shapes what is discovered, rather than on a universal ranking of optimization algorithms.

## 2. Likelihood, operations, and reward in scientific discovery

We first define what it means for a result to be new relative to an explicitly chosen knowledge framework and reference ensemble. We then distinguish three roles that can change over the course of discovery: likelihood models describe the candidates emphasized by existing observations; operations determine which new structures or processes can be constructed; and reward or property labels identify outcomes of interest and may guide future selection. These roles need not occur in a fixed order. A useful outcome may be recognized only after a candidate is realized, while known or newly discovered rewards can also shape the representation learned for subsequent searches. We then introduce measurable criteria for novelty and compare representative algorithm families. This separation describes the functions of a discovery system rather than placing algorithms into mutually exclusive categories.

### 2.1. Novelty within a fixed knowledge framework

The meaning of novelty depends on the reference against which a discovery is evaluated. A previously unseen instance of a familiar class, a new combination of familiar factors, an unobserved structural family, a different processing pathway, and a previously unattained functional response represent different discoveries. A more fundamental form of novelty involves the identification of a new physical mechanism or the introduction of a new experimental capability. These latter developments may change the knowledge framework itself. Here we first consider the restricted, but experimentally tractable, case in which the scientific ontology, available physical laws, primitive capabilities, and measurement procedures are specified before the campaign, although a useful target or reward may be recognized subsequently. Observations, learned representations, proposal distributions, and property estimates can evolve during the campaign without requiring a change to this underlying knowledge framework.

Let $K$ denote the specified scientific knowledge framework and $\mathcal{X}_K$ the set of expressible candidate objects or processes. The discovery problem can then be characterized by three complementary roles:

$$\mathfrak{D}_K = (\mathcal{X}_K, L_K, \mathcal{O}_K, R_K) \tag{1}$$

where $L_K$ describes statistical plausibility, $\mathcal{O}_K$ specifies admissible operations, and $R_K$ specifies the reward or utility associated with an outcome. We use the term likelihood in a broad sense to denote a prior, candidate distribution, or statistical plausibility model, rather than exclusively the likelihood of observed data conditional on parameters. When a normalized candidate distribution is available, it is denoted explicitly by $p(x)$. Not every discovery algorithm needs an explicit model of this distribution. Similarly, a property posterior is not itself a candidate likelihood. These distinctions are important when comparing generative and predictive models.

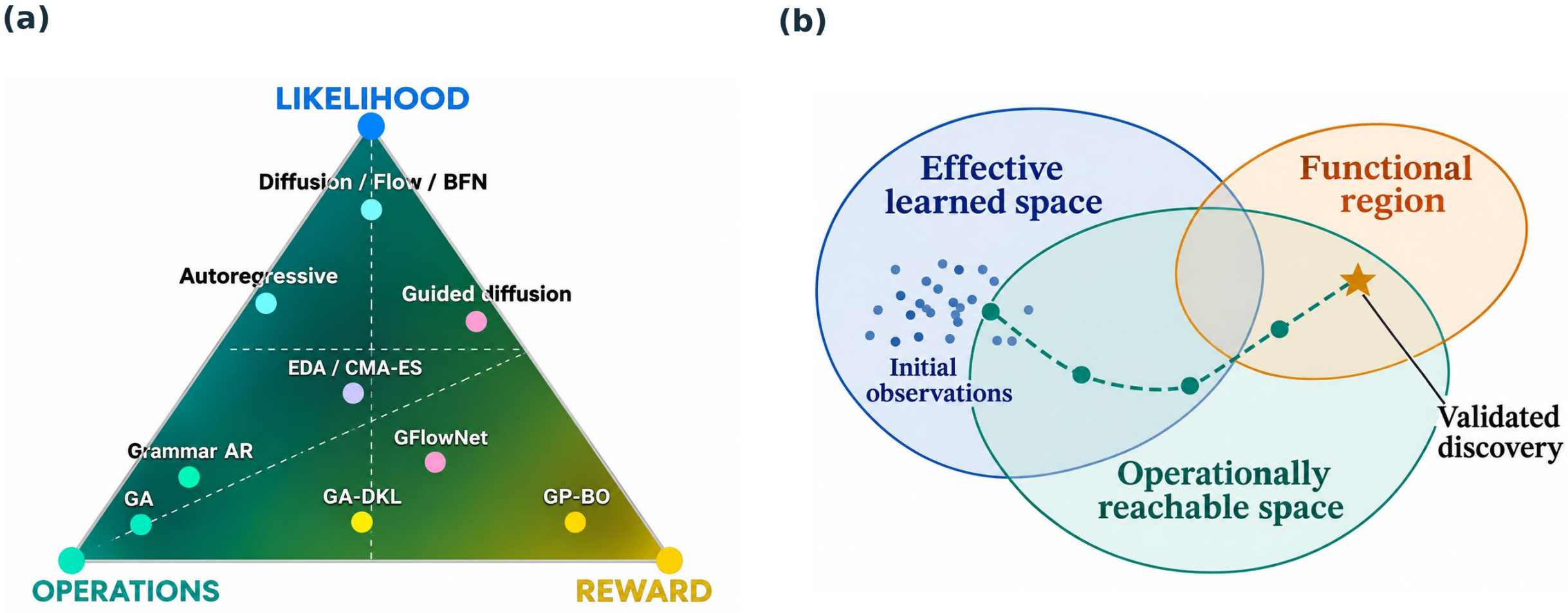

**Figure 1.** Likelihood–operations–reward framework and candidate accessibility. (a) Schematic placement of algorithm families within likelihood, operations, and reward. (b) Initial observations, effectively learned candidates, operationally reachable space, and the functional region; the star denotes a validated discovery.

Figure 1 illustrates these roles. In Fig. 1(a), representative discovery algorithms are placed within the likelihood–operations–reward triangle according to how strongly they rely on learned distributions, on explicit construction or edit operations, and on externally defined rewards. The triangle is a conceptual organization rather than a quantitative embedding in barycentric coordinates: many methods couple all three roles, and their position depends on implementation. Figure 1(b) separates the initial observations, the region effectively learned by a generative model, the region reachable through the available operations, and the functional region; a validated discovery lies where operational reachability and functional utility overlap. Together, the two panels provide the language used throughout the paper to distinguish statistical novelty from physically actionable and functionally useful discovery. Finally, the operations used to modify a candidate’s representation must be distinguished from the physical interventions that the candidate represents.

## 2.2. Likelihood-driven discovery

Statistical generative models, such as VAEs, diffusion models, flow matching, and autoregressive models, learn a distribution over candidate objects and sample from it [21, 22, 23, 24]. They can produce candidates absent from their training data in three ways: by sampling rare regions of the learned distribution, by recombining factors learned from different examples, or by extrapolating along directions built into the architecture. For example, a model that respects a symmetry can generate the symmetry-related partners of a training example even if those partners were never observed. None of these mechanisms amounts to discovering a new rule for constructing objects. In the idealized limit of exact recovery of a specified reference distribution, sampling does not access classes assigned zero probability by that distribution. Practical neural models are not exact and do produce examples outside their training set, but such examples are not automatically valid and do not by themselves add new functionality [10, 23].

Conditioning or guiding a generative distribution toward desirable properties is a natural extension of the generative approach. A simple formal illustration is to optimize a proposal distribution $q$ by balancing expected utility and departure from a reference distribution $p_0$:

$$\max_{q \ll p_0} \left[ \mathbb{E}_q[R(x)] - \lambda D_{\mathrm{KL}}(q \| p_0) \right], \quad \lambda > 0 \tag{2a}$$

$$q^*(x) = Z^{-1} p_0(x) \exp(R(x)/\lambda) \tag{2b}$$

where $Z$ normalizes the distribution, provided it is finite. Reweighting of this kind only moves probability between candidates that the reference distribution already contains: a candidate with zero reference probability still has zero probability after guidance. This limitation belongs to the reweighting formulation of Eq. (2), not to every guided or retrained neural model, and such models may still generate unfamiliar objects. Adaptive sampling, latent-space search, and guidance are different ways of steering proposals in this sense [25, 26, 27, 28]. For continuous generators, the practical question is usually not whether a candidate has nonzero probability, but whether it is likely to be sampled within a finite budget.

## 2.3. Operation-driven discovery

An alternative to learning a distribution over complete objects is to specify transformations by which objects can be constructed. For a starting candidate $x_0$ and a sequence of admissible operations $o_j \in \mathcal{O}_K$, a reachable candidate is described by

$$x_n = o_n \circ o_{n-1} \circ \cdots \circ o_1(x_0) \tag{3a}$$

$$\mathcal{X}_O(B) = \{x_n\text{:admissible path from } x_0,\ C(o_1, \ldots, o_n) \leq B\} \tag{3b}$$

where $C$ denotes the cost of a path and $B$ the resource budget. The notation assumes deterministic operations for clarity; stochastic transitions require probabilities of accessibility and success. The starting inventory and constraints are also part of the definition. Explicit operations impose inductive biases different from those of a statistical generator. They may introduce new combinations or structures that receive negligible probability under a learned distribution, without requiring the latter to have learned their statistical representation. Conversely, an operation-based search is limited by the states accessible through its declared operation space and can fail to explore accessible regions under finite budgets. Grammar-based design, evolutionary algorithms, and program search are examples of this principle [29, 17]. The description of construction complexity through reusable substructures in assembly theory provides another related perspective [30]; however, formal constructibility should not be conflated with physical reachability or utility. An evolutionary algorithm is a particular realization of Eq. (3) in which mutation and recombination act on a genotype and a rendering map converts the genotype into a candidate ($\Phi$ in Eq. (6a)). The same variation-and-selection principle therefore defines different reachable sets for different genotype spaces.

## 2.4. Reward-driven discovery

Likelihood and operations describe the candidate space and the transformations used to explore it, whereas reward identifies the outcomes that are sought or subsequently recognized as useful. A reward may direct a search from the outset, be assigned after the exploration reveals an unexpected response, or become a property label used to revise the learned representation and subsequent objectives. Candidate distributions may be directed toward a region associated with high predicted value, and experiments may subsequently confirm that a previously unattained response can be realized. The relevant property model is then a forward predictor $p(R \mid x, D_n)$, conditional on the observation history $D_n$, rather than an inverse generator $p(x \mid R)$. The two objects answer distinct questions: what functionality follows from a candidate, and what candidates are compatible with a desired functionality. Bayesian optimization uses the former to allocate expensive evaluations [31, 32]; property-conditioned generation uses the latter to propose structures. Both require physical evaluation when the predictive or inverse model is unreliable outside its training region.

A reward may specify a known property or a combination of property and cost. Reward-driven navigation can also be redirected, for example from immediate task performance toward unfamiliar behaviors, and quality-diversity methods retain useful alternatives rather than a single maximizer [15, 16]. Under the fixed-knowledge assumption, novelty in reward space refers to new attained values, combinations, or responses under declared objectives. The discovery of a previously unrecognized property or the revision of the scientific objective is a distinct problem involving knowledge evolution.

## 2.5. Quantifying useful novelty

A discovery campaign begins with observations and available operations, but its functional targets may be specified in advance or recognized from the outcomes of exploration. The question that distinguishes discovery from optimization is then which novel elements of the space of possible objects are found along the way, in addition to new functionalities. To answer it, we distinguish the initial reference ensemble, the effective learned space of a statistical generator, the expressible space determined by a representation, the operationally reachable space, and the space of candidates satisfying a functional criterion. Figure 1(b) schematically illustrates their relationships. The sets need not be nested except where required by their definitions. In particular, an expressible candidate may not be generated with appreciable probability or reachable under a given operational budget. Statistical novelty does not imply physical value, and a novel physical behavior may be accessed by a comparatively familiar intervention. A candidate that is unfamiliar relative to the initial ensemble and that also satisfies independent validity and functional criteria constitutes a useful discovery at the specified level of description.

For a candidate $x$, let $N_0(x)$ describe its dissimilarity to the initial observations under a specified representation-independent metric. We characterize discovery using this distance together with the verified reward attained within a given physical evaluation budget. Novelty and reward are reported separately to distinguish conservative optimization, ineffective exploration, and useful discovery. Structural, operational, dynamical, and functional novelty are not collapsed into a single universal score. The distance definition and the statistical analysis are given in Supplementary Notes S6 and S5.

## 2.6. Classification of discovery algorithms

The LOR framework can be used to analyze existing discovery and generative algorithms in a common language (Table 1). For each algorithm we ask where the search starts, what it is allowed to do, and where it is directed: the likelihood describes the starting point, the operations describe the permitted moves, and the reward describes the goal. Novelty is not a fourth role but a metric, which measures how far the realized candidates lie from the starting point, or a reward that can be used to guide the exploration process.

Gaussian-process Bayesian optimization, for example, has no learned candidate distribution. It selects candidates by optimizing an acquisition function over a fixed design space, and its goal is the measured objective. VAE-based Bayesian optimization, as in our earlier work [19], starts from a decoder trained on a chosen family of candidates and performs the same acquisition-driven search in the latent space, so it remains largely within that family. A genetic algorithm starts from an initial population, acts through mutation and recombination, and is directed by a fitness function; it has no explicit likelihood, although its operators and initial population impose an implicit bias. A GFlowNet couples likelihood and reward by learning a proposal policy through reward-based training, and a DKL model estimates a property posterior but does not by itself generate candidates. The classification therefore describes roles rather than mutually exclusive algorithm families, and it allows different candidate-generation strategies to be compared using the same physical evaluator and, where appropriate, the same property-modeling architecture. Throughout this work, novelty refers to new structures, here new control waveforms, observed in the structural space relative to the initial observations, whereas reward refers to the functional goal. The full classification and additional variants are documented in Supplementary Table S1.

**Table 1.** Selected discovery algorithms in the likelihood–operations–reward framework.

| Method | Statistical model | Proposal / action | Selection / goal | Potential novelty | Ref. |
| --- | --- | --- | --- | --- | --- |
| VAE | Learned candidate distribution | Latent sampling / decoding | Reconstruction objective | New samples from a learned family | [21] |

| Method | Statistical model | Proposal / action | Selection / goal | Potential novelty | Ref. |
| --- | --- | --- | --- | --- | --- |
| Property-supervised VAE | Joint representation + property model | Latent generation / search | Predicted property / acquisition | Function-directed candidate variation | [33] |
| Diffusion | Learned denoising score | Iterative denoising | Distribution matching | Statistical or compositional variation | [22] |
| Guided diffusion | Score + conditioning or guidance | Guided reverse sampling | Property or utility guidance | Reward-directed proposals | [26] |
| Flow matching | Learned probability flow | Integrate generative vector field | Flow-fitting objective | Continuous generative exploration | [24] |
| Bayesian flow network | Distribution-valued model state | Sequential Bayesian updates | Model likelihood / conditioning | Alternative probabilistic paths | [34] |
| Autoregressive generation | Conditional token probabilities | Sequential token generation | Likelihood or conditioning | Novel combinations of components | [35] |
| Genetic algorithms | Implicit evolutionary population | Mutation / crossover | Measured fitness | Constructive variation | [36] |
| GP–BO | Gaussian-process property posterior | Acquisition optimization | Measured objective | Efficient functional exploration | [31] |
| DKL–BO | Learned features + GP posterior | Acquisition optimization | Measured objective | High-dimensional property search | [37] |
| GA–DKL | DKL property surrogate | Genetic proposal pool | Bayesian acquisition | Constructive + functional search | [20] |
| GFlowNet | Reward-conditioned policy | Sequential construction | Positive terminal utility | Diverse useful candidate modes | [38] |
| QD / MAP-Elites | Elite archive; optional surrogate | Mutation over descriptor cells | Quality + coverage | Diverse high-quality behaviors | [16] |

The underlying literature includes conditional generative models [39], grammar-based VAEs [29], Bayesian flow networks [34], latent BO and sequence design [27, 40, 28], GFlowNets [38], and Bayesian algorithm execution [41]. The explicit separation of candidate generation and property prediction is particularly relevant to high-dimensional physical design, where the learned representation of structural similarity may differ from the representation needed to predict functionality.

## 3. Model system and computational methods

To examine these distinctions in a controlled setting, we use a disordered ferroic lattice in which the intervention is a time-dependent electric field and the measured outcome is a terminal polarization-curl reward. We first specify the physical simulator and its numerical limitations, then describe the proposal and surrogate-learning methods and the representations of processing histories; the matched evaluation protocol is given in Section 4.1. The goal is to compare discovery strategies using a common physical response while retaining the important differences between their candidate spaces and optimization implementations.

### 3.1. FerroSim as a model of materials processing

We use the FerroSim (FerroSIM) lattice model previously employed for virtual process embeddings and DKL-augmented genetic search [19, 20]. Unlike inverse design of a static structure, the optimization variable here is an applied electric-field history. The resulting polarization texture evolves under a physical model. This provides a means of distinguishing novelty of a processing trajectory from novelty of the resulting material behavior and functionality.

We consider a two-dimensional lattice of continuous vector polarization variables $\mathbf{P}_{ij} = \left(P_{x,ij}, P_{y,ij}\right)$. The local energetics are described by a tetragonal Landau expansion, nearest-neighbor coupling, a quenched local field, coupling to the time-dependent external electric field, and a depolarization contribution. A schematic free-energy description is

$$F = F_{\text{Landau}} + F_{\text{coupling}} + F_{\text{defect}} + F_{\text{dep}} + F_{\text{field}} \tag{4a}$$

$$\frac{d\mathbf{P}_{ij}}{dt} = -\Gamma \frac{\partial F}{\partial \mathbf{P}_{ij}} \tag{4b}$$

where $\Gamma$ is a kinetic coefficient. The exact discretized equations, boundary treatment, and numerical parameters of the benchmark are summarized in Supplementary Note S2. The externally applied field is spatially uniform and directed along the $x$ axis. A candidate waveform $E(t)$ is applied to the lattice with a specified initial state and frozen disorder realization $\xi$. The simulator returns the spatial polarization distribution at the terminal time and, when requested, the time-dependent polarization field. The terminal sum of absolute discrete polarization curl provides the scalar reward:

$$R(E, \xi) = \sum_{i,j} \left| c_{ij}(T; E, \xi) \right| \tag{5a}$$

$$c_{ij}(t) = 1/2 \left( P_{y,i+1,j} - P_{y,i-1,j} - P_{x,i,j+1} + P_{x,i,j-1} \right) \tag{5b}$$

where the indices in the curl diagnostic wrap periodically. The lattice dynamics in the current implementation use finite-grid nearest neighbors. Consequently, the whole-grid reward is accompanied by an interior-curl diagnostic; high curl alone does not establish the formation of stable or quantized topological defects. The optimization target is the final response after application of the complete waveform and terminal hold, rather than the instantaneous response under a strong electric field.

The physical problem involves competing tendencies: an applied field biases polarization alignment, local defect fields favor spatial heterogeneity, and intersite coupling promotes correlated configurations. The sequence and timing of field changes determine the accessible states. We use a reference lattice of 20 × 20 sites with 19 nonzero defects and an ensemble of rearrangements of those vectors. The same field history can yield different responses across these realizations, so search strategies are compared on paired realizations. The dynamics are integrated with a subdivided fourth-order Runge–Kutta scheme (Supplementary Note S2).

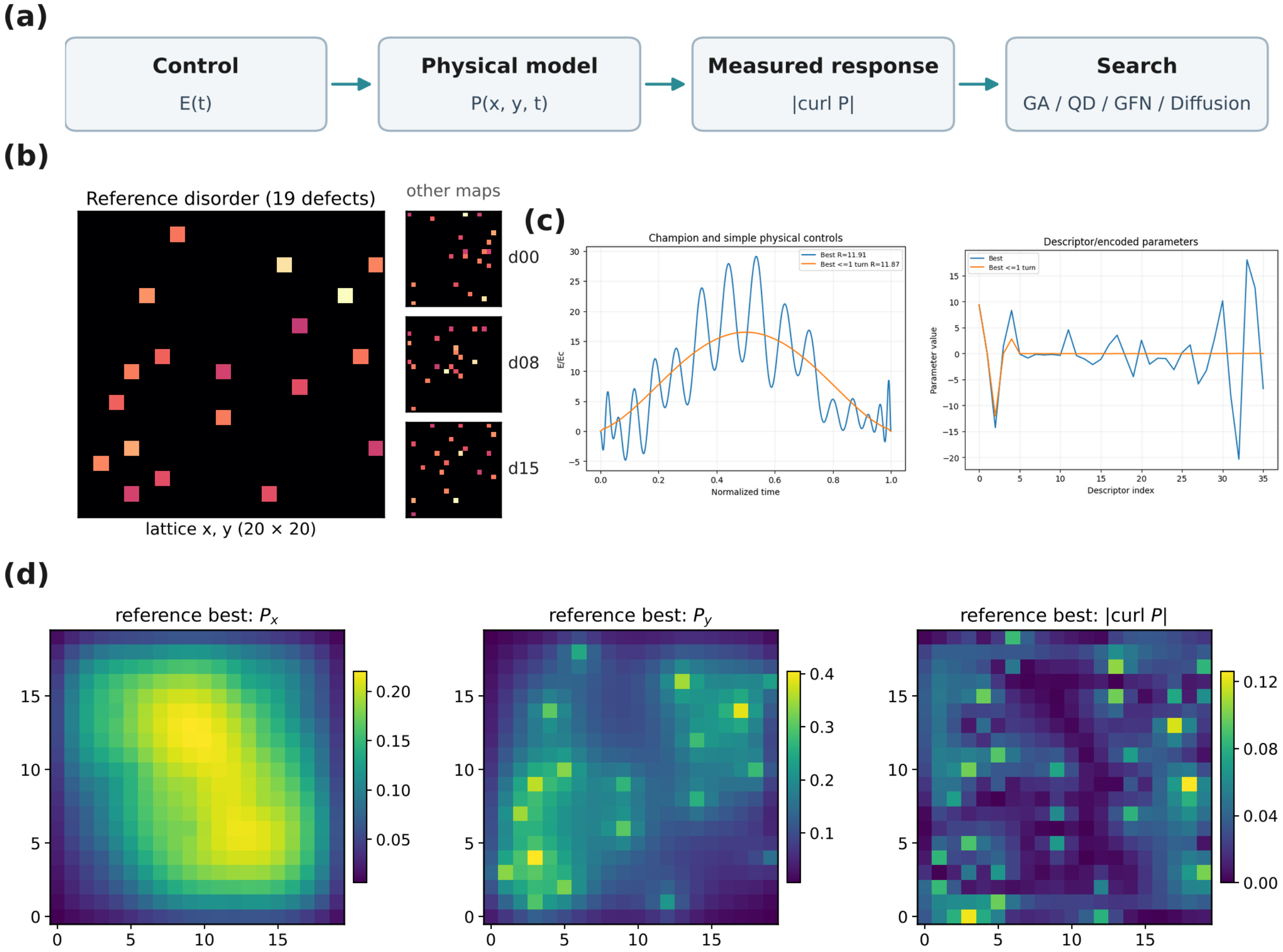

**Figure 2.** FerroSim processing-history benchmark. (a) Control, physical model, measured terminal polarization curl, and search. (b) Historical reference disorder with 19 fixed defect vectors and spatially rearranged examples. (c) Representative high-reward and ≤1-turn Legendre controls, with the associated physical Legendre coefficients. (d) Terminal $P_x$, $P_y$ and $|\nabla \times \mathbf{P}|$ maps on the reference disorder under the highest-reward Legendre control. Panels represent a controlled simulation rather than an experimental material measurement.

Figure 2 summarizes the benchmark as a process–structure–function problem. A complete waveform is applied to the same initial polarization state for a fixed disorder map, and the resulting final polarization field determines the scalar curl reward. The disorder images illustrate controlled changes to the spatial arrangement of quenched fields. The control panels contrast a high-reward waveform with a lower-complexity alternative, while the terminal maps show the resulting spatial response. Because the lattice and defect model are intentionally simple, these maps should be interpreted as simulated polarization textures rather than evidence of experimentally established domain topology.

### 3.2. Discovery algorithms

All proposal mechanisms compared here can propose controls absent from their initial evaluated sets, but they do so in different ways. In the genetic algorithm (GA), new candidates arise from mutation and recombination of the genotype; in quality-diversity (QD) search, from the requirement to populate distinct descriptor cells; in the GFlowNet, from sampling several high-utility modes of a learned constructive policy; and in guided diffusion, from uncertainty-directed guidance of a learned candidate distribution. In the LOR framework, GA and QD are operation-driven, the GFlowNet and diffusion proposers learn a candidate distribution and are likelihood-driven, and a common DKL surrogate estimates reward for the four modal methods. The VAE-based optimization of our earlier work [19] is the limiting likelihood-driven case, in which search is confined to the decoded family.

### 3.2.1. Historical virtual process embeddings and VAE-based optimization

In our earlier work [19], the design space was constructed by generating a family of physically motivated, exponentially modulated sinusoidal field histories. A VAE was trained on these histories to provide a low-dimensional continuous representation, after which Bayesian optimization in the latent coordinates selected processing trajectories for FerroSim evaluation. This approach addressed the high dimensionality of arbitrary time-dependent control by replacing direct optimization over waveform samples with optimization over a learned family of functions. It is therefore a clear example of likelihood-driven discovery: the waveforms that could be proposed were determined largely by the data used to train the decoder and by the bounds of the latent search domain.

The issue considered here is complementary to that historical result. A generative representation that faithfully captures the initially specified family may nevertheless have limited practical accessibility to useful waveforms beyond that family. Explicit amplitude, offset, or structural transformations can change this accessibility. Evolutionary search acts directly on the genotype, permitting constructions outside the initial observed controls within the chosen representation. We therefore cite [19] as the likelihood-driven precedent, but do not compare outcomes directly due to different field and defect histories chosen.

### 3.2.2. Common surrogate-assisted discovery loop

The present approach extends the earlier DKL–GA work [20] by separating the mechanism that proposes candidate waveforms from the statistical model used to select expensive evaluations. At iteration $n$, the measured archive $D_n$ contains pairs of candidate waveforms or their representations and terminal rewards. A proposal mechanism generates a candidate pool, a surrogate estimates the reward and its uncertainty, and an acquisition function prioritizes the next physical evaluations. Observed rewards are added to the archive and used to update the surrogate and, where applicable, the proposal generator. The evaluation workflow is summarized in Fig. 2(a).

$$D_n = \{(x_i, r_i)\}_{i=1}^{n}, \quad r_i = R(\Phi(x_i), \xi) \tag{6a}$$

$$\mathcal{C}_n \sim Q_n(\cdot | D_n) \tag{6b}$$

$$k_\theta(x, x') = k_0\big(h_\theta(x), h_\theta(x')\big) \tag{6c}$$

$$\alpha_n(x) = \mu_n(x) + \beta\sigma_n(x) \tag{6d}$$

Here $\Phi$ maps a candidate representation to its physical waveform, $h_\theta$ is a learned feature map, $k_0$ is a base kernel, and $\mu_n$ and $\sigma_n$ are the predictive mean and standard deviation. DKL [37] combines the feature map with a Gaussian-process property model. The feature and kernel parameters are trained on measured rewards, while the acquisition function balances exploitation and uncertainty-directed exploration. The acquisition is not a physical reward and the surrogate uncertainty is not automatically calibrated under severe distribution shift. Candidate generation and physical evaluation costs are accounted for separately.

The fixed-dimensional implementations share an architecture in which rendered waveform samples and an amplitude feature are mapped to a learned reward-predictive embedding. The full batch policy combines upper-confidence-bound selection, high-uncertainty selection, and a reserved set of common-prior controls. Adaptive-segment and programmatic implementations use their respective encodings and a UCB selection procedure. Therefore, identical physical budgets do not by themselves establish a strictly isolated representation effect; the comparison must retain these implementation distinctions or harmonize them in targeted ablations.

### 3.2.3. Genetic and quality-diversity proposals

In GA–DKL, candidate generation proceeds by stochastic mutations and, in the fixed-dimensional implementations, recombination of promising individuals. For adaptive controls, mutations can change the active structure of the representation, including the number or organization of waveform elements. The generation mechanism is not restricted to the range of a pretrained decoder, although it remains constrained by the representation and available operators. In the surrogate-assisted scheme, the evolutionary proposal pool is filtered by a Bayesian acquisition policy rather than evaluating every proposed offspring physically. This is related to the broader literature on surrogate-assisted evolutionary computation [42] and to our prior DKL-augmented genetic algorithm.

In QD–DKL, the proposal population additionally maintains high-quality representatives in descriptor-defined regions. Quality-diversity methods, including MAP-Elites [16], seek to illuminate a behavior space rather than retain only a global maximizer. In the present setting the descriptors characterize features of the applied field or program, such as turning points, active segments, or operation classes. As this archive describes candidate controls rather than necessarily distinct physical states, a separate physical-behavior analysis is required. Descriptors are defined separately in each genotype space, so archive coverage is not compared across spaces.

### 3.2.4. GFlowNet and guided diffusion proposals

GFlowNets learn stochastic constructive policies intended to sample terminal objects proportionally to a specified positive reward [38]. In the fixed-basis benchmark, the terminal utility used to train the proposer is a positive, bounded transformation of the current DKL acquisition, rather than a direct evaluation of every generated waveform. The learned policy is updated as new physical rewards become available. The objective is to generate a distribution over promising candidate families, potentially maintaining multiple modes of high acquisition. The implemented continuous autoregressive policy uses trajectory-balance training [43]; its realized coverage and agreement with the utility target remain empirical questions.

Diffusion proposals are trained to learn the statistical structure of the accumulated candidates through a noise-prediction objective [22]. During sampling, gradients of the differentiable DKL acquisition with respect to predicted clean coordinates guide candidate generation toward high predicted utility or uncertainty, complementing ordinary sampling and perturbation of previously observed candidates [26]. Both the reward-guided sampling and updating of the proposal distribution distinguish this approach from a frozen distribution-matching generator. We therefore assess OOD exploration empirically rather than assuming that guided diffusion cannot generate unfamiliar candidates.

For the adaptive segment representation, sequential-edit and denoising-inspired heuristics are also implemented, but these do not train a genuine GFlowNet or a reverse-diffusion neural model. They are reported as distinct heuristics. The programmatic grammar benchmark currently compares GA–DKL and QD–DKL under simple and expanded operation libraries; it does not contain trained GFlowNet or diffusion variants. The final comparison matrix and executed hyperparameters are given in Supplementary Notes S4 and S5.

## 3.3. Genotype spaces for processing histories

Evolutionary search is defined here in six genotype spaces (Fig. 3): three fixed-dimensional modal expansions (Legendre, Fourier, and cubic B-splines), adaptive piecewise-linear segments, a program of typed field operations, and the directly sampled 900-point waveform. Each space fixes what a mutation changes, e.g. the amplitude of a global or local basis function, the position or number of segment knots, the type and order of an operation, or the field value at individual time points, and therefore the direction in which search can leave the initial controls. Unlike the structured spaces, the direct genotype does not enforce endpoint or slew constraints; it is the least constrained space rather than a matched physical-control baseline (Section 4.3).

For the fixed-basis cases, the normalized waveform is written as an expansion in Legendre polynomials, Fourier sine functions, or cubic B-splines. With $u = t/T_d$ denoting normalized drive time and $E_c$ the field normalization, the representations are

$$E_{\mathrm{L}}(u)/E_c = \sum_{k=0}^{35} a_k P_k(2u-1) \tag{7a}$$

$$E_{\mathrm{F}}(u)/E_c = \sum_{k=1}^{34} b_k \sin(k\pi u) \tag{7b}$$

$$E_{\mathrm{S}}(u)/E_c = \sum_{k=1}^{36} c_k B_{k,3}(u) \tag{7c}$$

where $P_k$ and $B_{k,3}$ are the Legendre polynomial and cubic B-spline basis functions, respectively. Endpoint constraints impose zero field and zero slope in these implementations, leaving 32 independent coordinates per representation. Legendre and Fourier bases have global support, while spline components have local support. This affects the geometry of variations in the physical waveform and the corresponding reward landscape.

For the adaptive piecewise-linear representation, a waveform consists of a variable number of segments with positive durations and variable interior amplitudes. An insertion or deletion can change the number of active elements without fundamentally changing the accessible continuous time domain. For the grammar representation, the waveform is generated by compiling a sequence of typed operations with continuous parameters. The simple library contains ramps, holds, and reversals. The expanded library also permits pulses, active damped oscillatory ringdowns, and bursts. The genetic operations change the type, order, parameters, or number of primitives. A ringdown denotes an externally applied oscillatory field. The fixed grammar vocabulary permits novel sequences of supplied primitives, rather than autonomously inventing new primitive instrument capabilities.

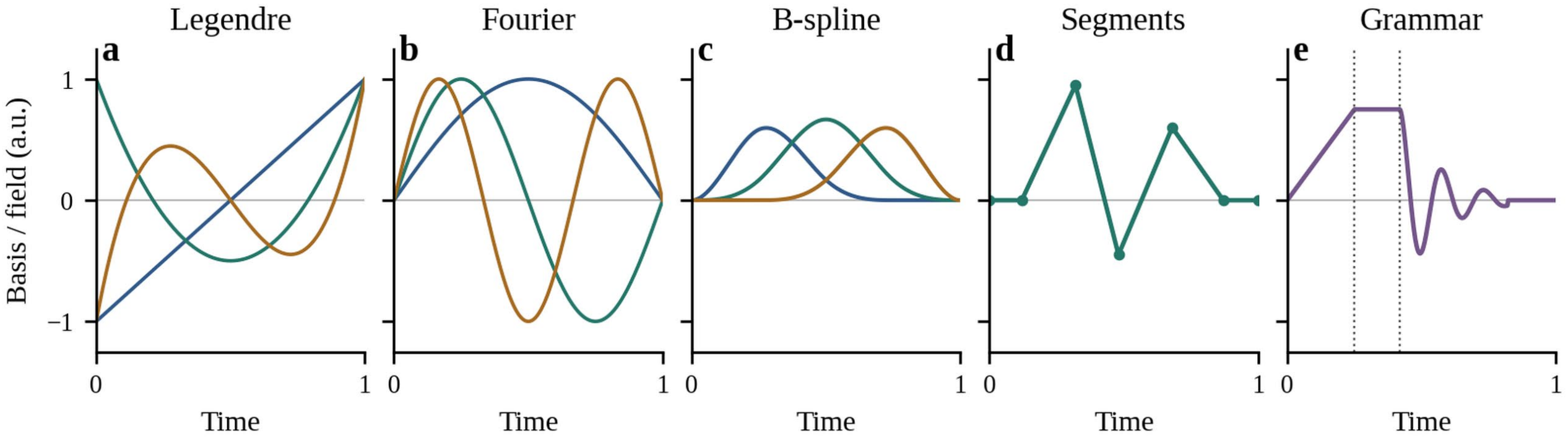

**Figure 3.** Genotype spaces in which evolutionary search is defined. Representative basis functions or genotype elements for (a) Legendre, (b) Fourier and (c) cubic B-spline expansions, (d) adaptive piecewise-linear segments with movable knots and (e) a program of field operations (ramp, hold and ringdown shown). The sixth space, the field sampled directly at 900 time points, is not drawn. Amplitudes are schematic.

## 4. Results

The results follow the argument of Section 2. We first ask whether evolutionary proposals leave the initial controls within a single genotype space, and how this differs from learned generative proposals (Section 4.2). We then compare reward and complexity across the six spaces (Section 4.3), and finally examine the accompanying polarization textures and the limits of the comparison (Sections 4.4 and 4.5). Only valid, directly evaluated terminal-curl rewards are reported, and comparisons are paired within disorder maps. Because initial controls, proposers and constraints differ between spaces, the estimand is the performance of each complete search system at a fixed budget, not the isolated effect of the coordinate system.

### 4.1. Benchmark and measurements

The benchmark varies both the proposal algorithm and the genotype space of the applied control. All experiments used a $20 \times 20$ polarization lattice with 19 fixed defect vectors; the first map is the historical reference and the other 19 maps are seeded spatial redistributions of those vectors. The initial polarization and the physical solver are common to all searches, with 900 applied-field samples followed by 50 steps at the final sampled field value, and the objective is the lattice sum of the absolute discrete curl of the final polarization. Each search was run on all 20 maps with optimizer seeds 0, 1, and 2, using 64 initial evaluations followed by 32 generations of 32 attempted physical evaluations per method and seed; the same seed identifiers do not imply identical initial waveforms across genotype spaces. Each modal space compares GA–DKL, QD–DKL, trained GFlowNet–DKL, and guided diffusion–DKL; Segments compares GA–DKL, QD–DKL, and two search heuristics; Grammar compares simple and full operation libraries, each with GA–DKL and QD–DKL; and Direct compares three pure genetic operators without a surrogate. Equal per-method budgets do not imply identical numbers of distinct simulations, because the initial observations are cached and reused differently. The oracle implementation and the defect-map ensemble were verified to be identical across spaces, whereas the initial waveform distributions and proposal procedures remain specific to each space. Complete source-level specifications, accounting, and limitations are given in Supplementary Notes S1–S5.

For each genotype space and map, we identify the maximum valid measured reward across the methods and seeds executed in that space. We also select the maximum among controls whose rendered field has at most one prominent turn, with prominence fixed at 2% of the peak-to-peak field excursion; the number of prominent turns is the measure of waveform complexity used throughout. These quantities are best-of-archive statistics, not global optima. The evaluation is given in Supplementary Table S2; invalid evaluations (fewer than 0.01%) are retained in accounting and omitted from reward maximization.

## 4.2. Searching beyond the initial smooth controls

We begin with the Legendre representation, where four proposal methods use the same FerroSim evaluator, DKL model, and initial observations. These starting controls include zero field, smooth pulses with different amplitudes, several oscillatory waveforms, and samples drawn from a broader prior. Figure 4 plots measured reward against the number of prominent turns on the reference disorder. The evolutionary proposers (GA–DKL and QD–DKL) populate the full complexity range and extend the reward front to 20–30 turns, whereas, under the executed proposer-training settings, the highest-reward candidates of GFlowNet–DKL and diffusion–DKL have five turns or fewer; their many-turn candidates have low reward. Beyond one turn the front is nearly flat: the zero-field control gives a curl of about 10.45 on this map, the best single smooth pulse reaches 11.87, and the most complex controls reach 11.91 (Fig. 2c).

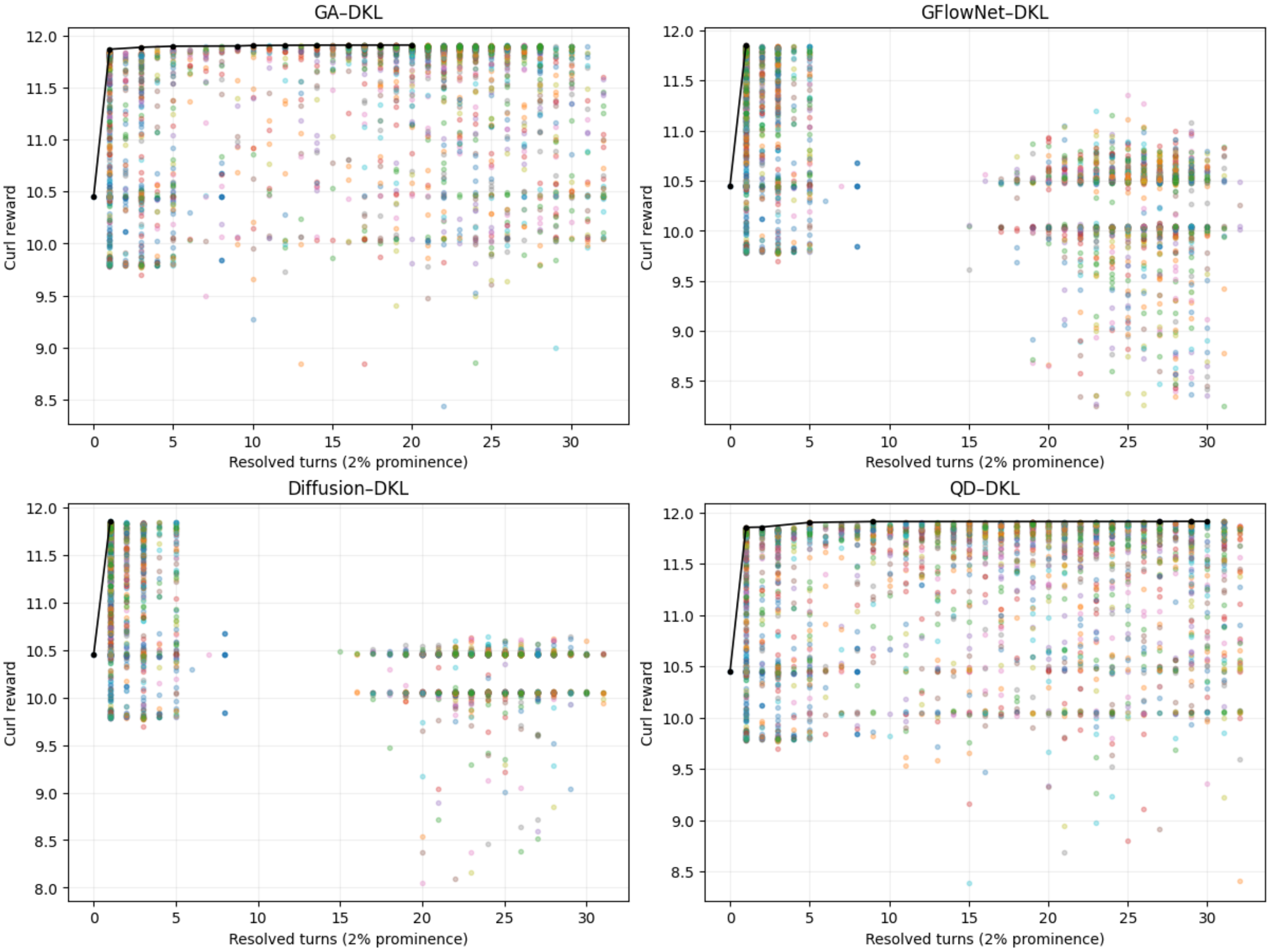

**Figure 4.** Legendre reward–complexity landscape on the reference disorder. Terminal polarization curl from valid simulator evaluations is plotted against the 2%-prominence turn count for GA–DKL, GFlowNet–DKL, diffusion–DKL, and QD–DKL. Black lines indicate empirical non-dominated fronts within each method’s evaluated set, not certified global Pareto boundaries.

The same contrast appears in the path of the incumbent through the genotype space (Fig. 5). In the run shown, the best-so-far control of the GFlowNet and diffusion proposers remains the initial smooth pulse for all 32 generations, whereas GA and QD replace it within the first few generations and keep adding higher-order Legendre components, so that the incumbent field acquires progressively finer temporal structure. The heat maps thus describe search history of the waveform.

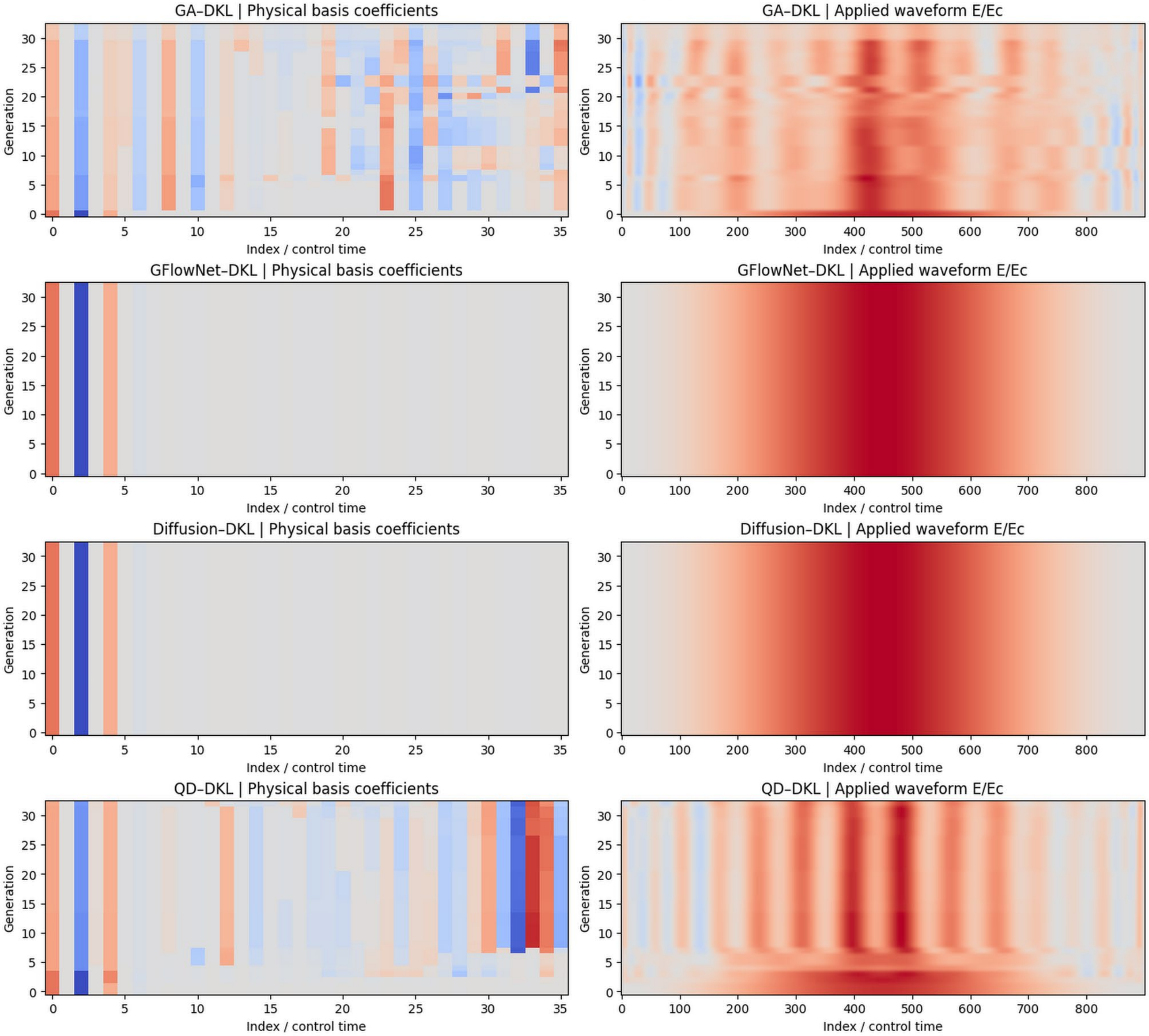

**Figure 5.** Evolution of best-so-far applied fields and their coefficient representations for Legendre control. Each coefficient/field pair corresponds to a search method, with the vertical axis showing 32 generations; color encodes physical coefficient value or waveform amplitude, not the curl reward. This figure illustrates search-history dynamics, not a physical time series of the material.

Exploring beyond the initial controls yields a modest additional reward. In Legendre, the mean best reward per run is 0.16–0.17 curl units higher for the evolutionary proposers than for the generative ones (Supplementary Fig. S1). The evolutionary champions need a median of 14–17 prominent turns to retain 95% of their improvement over the shared initial baseline and 19–21 turns to retain 99%, compared with a median of one turn and at most five for the generative proposers (Fig. 6a). Measured as a distance rather than a turn count, the evolutionary champions also lie further from the initial archive: the amplitude-invariant distance $N_0$ to the nearest of the 64 initial controls has a median of 0.34–0.36 for GA–DKL and QD–DKL, compared with 0.13–0.14 for GFlowNet–DKL and diffusion–DKL, and about a quarter of the generative champions are, within the recovery floor, still one of the initial waveforms (Fig. 6b), as in the run of Fig. 5. In these runs, the mutation-based proposers achieve a modest incremental reward at substantially greater waveform complexity, so reward and complexity should be assessed together.

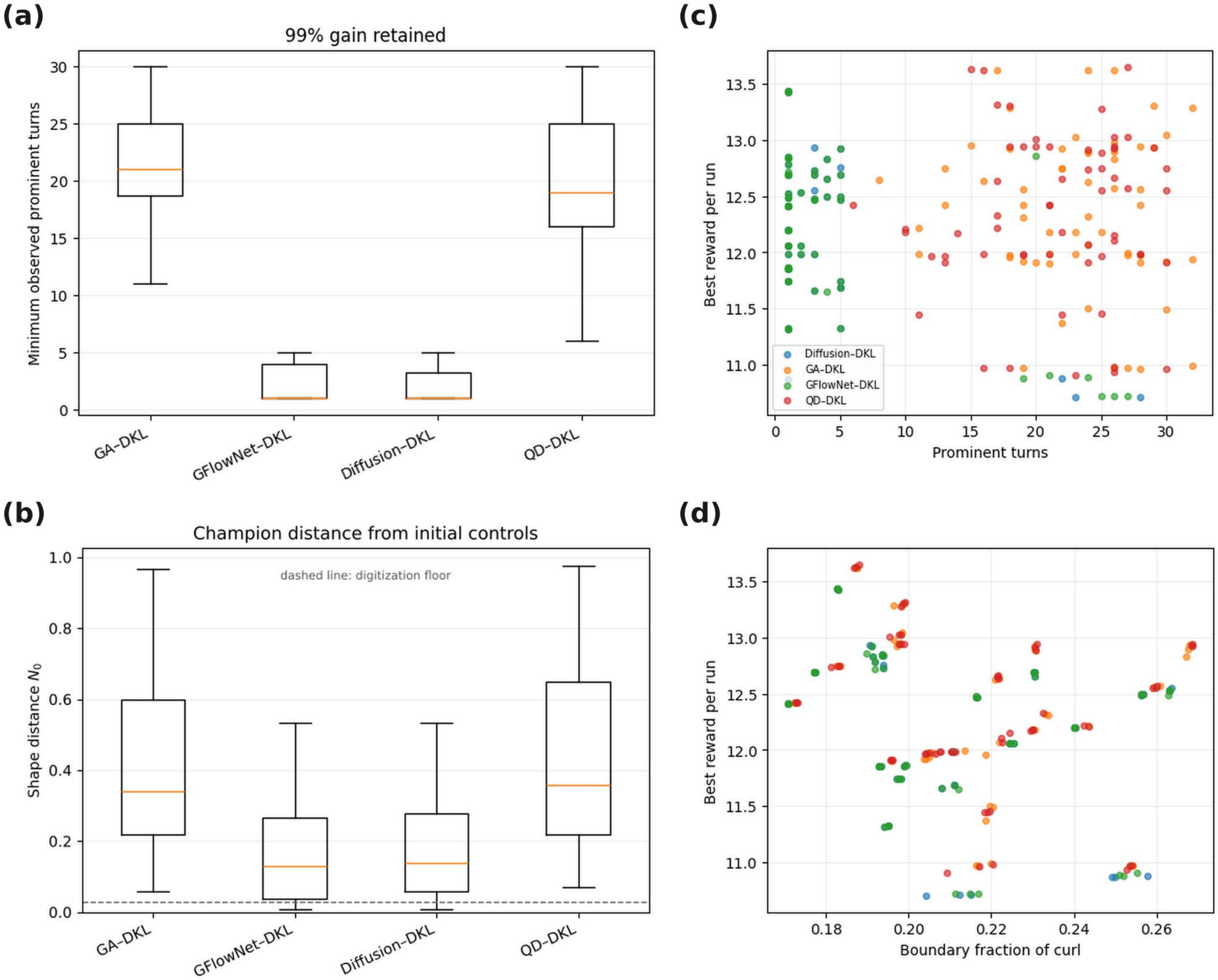

**Figure 6.** Complexity and departure of the Legendre champions by proposer. (a) Minimum number of prominent turns needed to retain 99% of a run’s improvement over the shared initial baseline. (b) Distance $N_0$ of each run’s champion waveform from the 64 initial controls, defined as the relative L2 residual after the best amplitude-scaled match to any initial control, so that it is insensitive to the overall amplitude. Waveforms were recovered from the notebook’s rendered incumbent plots; the dashed line marks the recovery floor, the largest $N_0$ obtained for the generation-0 incumbents, which are themselves initial controls. (c) Best reward per run against prominent turns. (d) Best reward per run against the boundary fraction of the curl. Points in (c, d) are individual-run champions pooled over disorder maps and seeds.

### 4.3. Reward and complexity across genotype spaces

Figure 7 compares the empirical reward–complexity fronts across structured spaces. Within Fourier (Fig. 7a), the evolutionary proposers again occupy the high-complexity end of the front. Across spaces (Fig. 7b,c), the fronts differ in shape as well as height. On the reference map all fronts lie within 0.1 curl units of each other; on map d08, Segments reaches the best Fourier reward with 8 turns rather than 27, and Legendre exceeds both from about seven turns onward, reaching its highest reward at 15. The implemented genotype space and its search operations thus shape the empirical complexity at which a given reward was observed.

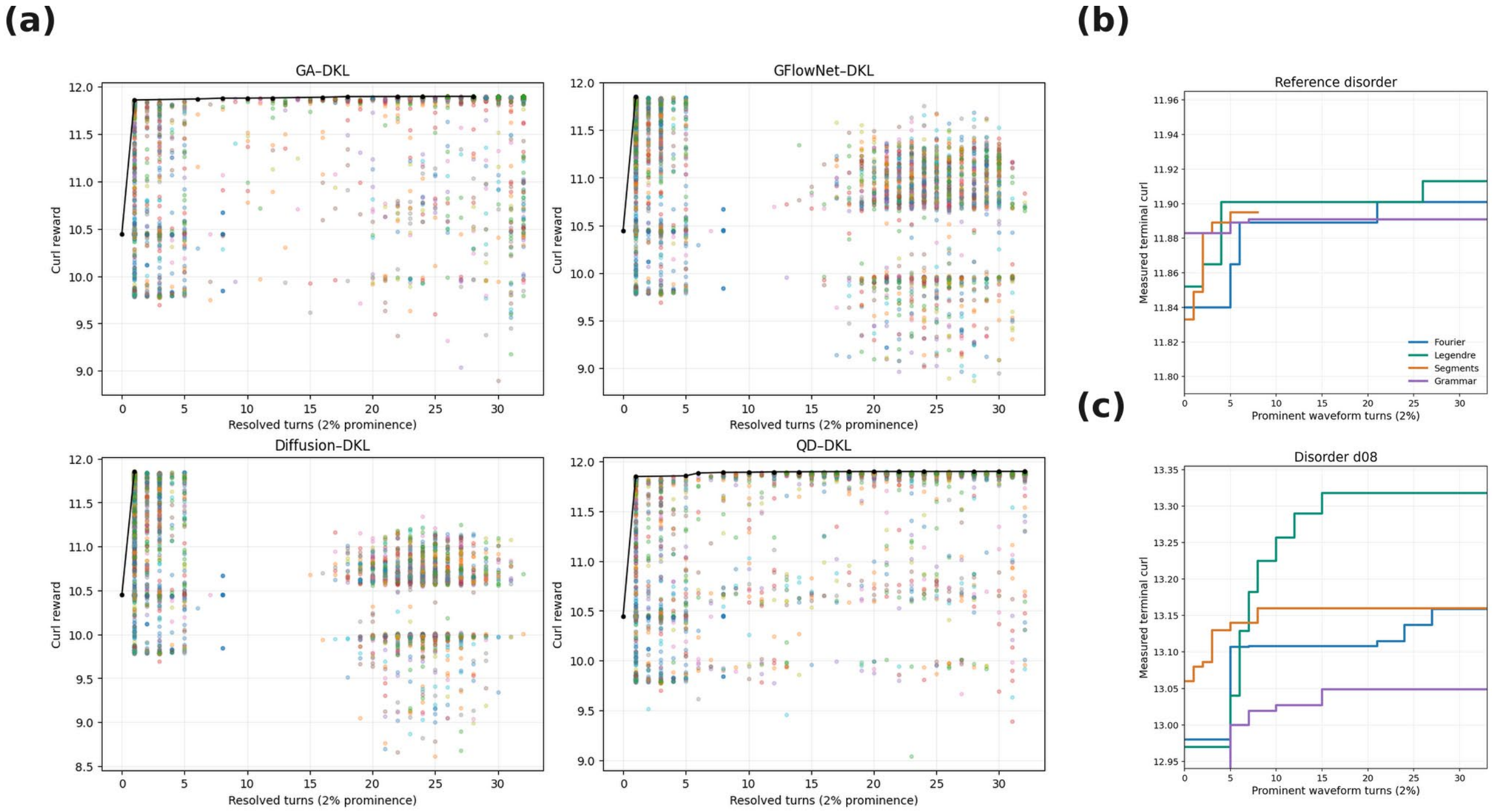

**Figure 7.** Observed reward–complexity tradeoffs in structured control spaces. (a) Four Fourier proposal methods on the reference disorder: simulator-measured candidates and empirical within-method nondominated fronts. (b,c) Overlaid Pareto envelopes for Fourier, Legendre, Segments, and Grammar on the reference and d08 disorder realizations, respectively. The overlaid traces in (b,c) were reconstructed from saved plotting output; quantitative conclusions use the per-map summaries in Supplementary Table S3.

The same pattern holds for the winning controls on all 20 maps (Fig. 8a; Supplementary Table S3). Winners average about 5 prominent turns in Segments and 11 in Grammar, compared with 21–30 in the modal expansions and 14 in Direct. Turn counts are shape descriptors of the rendered waveform, not hardware costs: a direct control can have few prominent turns yet contain sharp steps, and a modal control can be smooth despite many shallow extrema.

Interestingly, most of the attainable reward is already available to the simplest controls. In every space, the best control with at most one prominent turn comes within 0.03–0.23 curl units of the unrestricted winner on average, less than 2% of the reward (Fig. 8b; Supplementary Table S3). The additional complexity of the winners therefore buys a small increment, and its size depends on the space: it is smallest for Grammar and largest for Direct and Legendre. Among one-turn controls, Direct leads on 12 of 20 maps and Grammar on five. Because this is a retrospective restriction of the search archives, it bounds from below, rather than establishes, the optimum of a one-turn-constrained search.

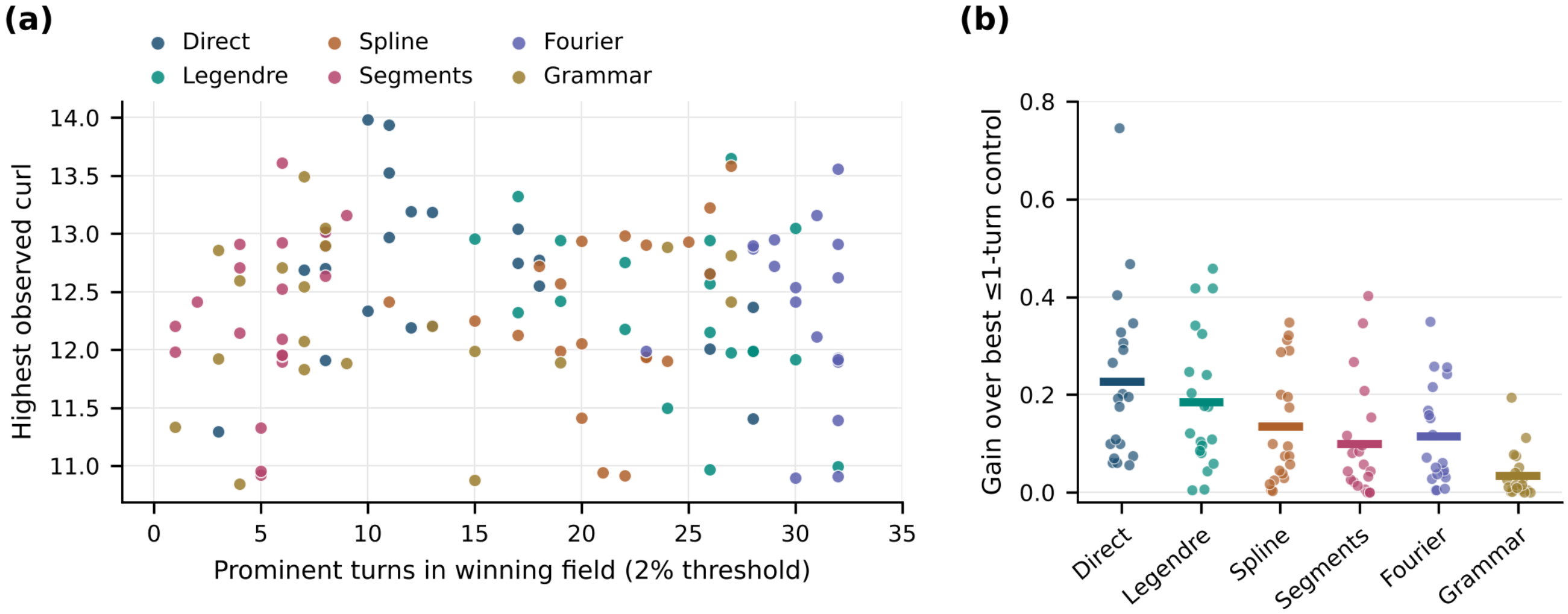

**Figure 8.** Achieved functional reward versus waveform shape complexity across the six genotype spaces. (a) Best observed reward per disorder map plotted against the number of prominent turns of that winning waveform. (b) Additional reward obtained by the unrestricted winning control relative to the best observed ≤1-turn control on the same map. Each point summarizes a map-level archive champion; these panels are not a full multi-space Pareto frontier.

The least constrained space reaches the highest reward. Direct exceeds the best of the five structured spaces on all 20 maps (Fig. 9a); its mean paired advantage over Legendre, the strongest structured space, is 0.33 curl units (95% disorder-bootstrap interval 0.26–0.40; Fig. 9b), and Legendre in turn leads the structured spaces on 19 maps. This advantage cannot be attributed to the genotype space alone: the direct genotype has 900 free samples instead of 32 coordinates, admits steps and a nonzero final field, starts from a different initial archive, and is searched by a pure GA without a surrogate. The result describes the implemented unconstrained search at the evaluated budget, not a general disadvantage of surrogate guidance or structured spaces. The final 50 simulation steps retain the last sampled field. This behavior is strongly dependent of the endpoint (zero vs. non-zero field, see Supplementary Note S2).

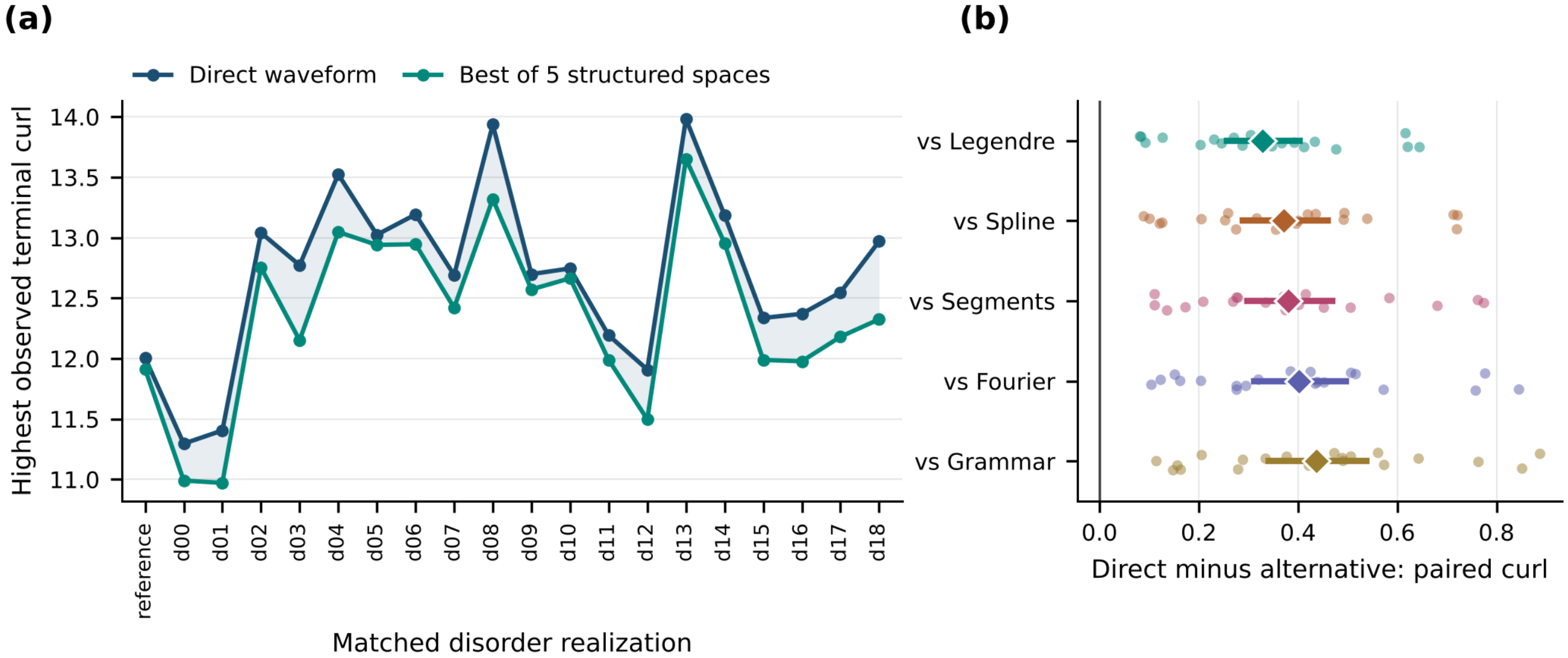

**Figure 9.** Paired comparison of Direct Waveform with the structured genotype spaces on the same disorder configurations. (a) Maximum valid terminal curl found per disorder using Direct Waveform and the best of the five structured spaces, pooled over methods and optimizer seeds. (b) Within-map Direct-minus-alternative reward differences for Legendre, Spline, Segments, Fourier, and Grammar,

including disorder-level summary markers and uncertainty intervals. These comparisons describe achieved, finite-budget best-of-archive performance; they do not isolate the effect of the genotype space from differences in search implementation or physical constraints.

Within a space, the variants of operation-driven search differ little. Run-mean rewards differ by about 0.01 curl units between GA and QD in Legendre and among the variants in Segments, Grammar and Direct. The gap between evolutionary and generative proposers in Legendre is 0.16–0.17, with the same ordering in Fourier and Spline, and mean best-of-map rewards differ by up to 0.44 between spaces (Supplementary Table S3 and Fig. S1). In these executed settings, differences among genotype-space search systems exceed many differences among closely related evolutionary variants; this does not establish a universal ordering of search methods.

## 4.4. Terminal polarization textures

Figure 10 shows how the terminal polarization changes as the incumbent control improves in a Legendre search, including the initial terminal polarization and curl maps and the same maps at two later incumbents, together with four descriptive statistics. It describes the internal materials responses to successive optimized inputs, not one material trajectory.

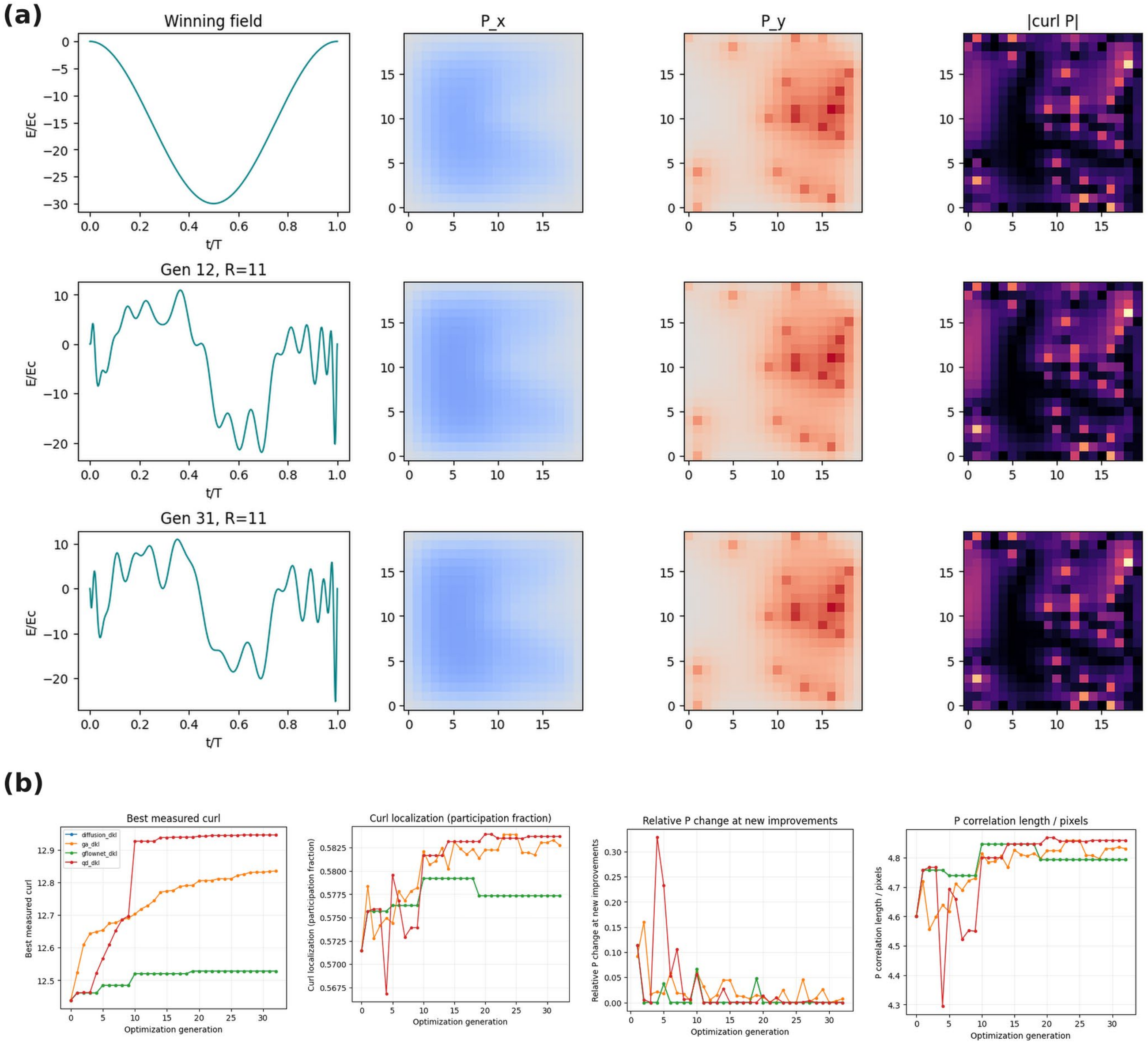

**Figure 10.** Texture changes during Legendre-based discovery. (a) Applied control histories and terminal $P_x$, $P_y$ and $|\nabla \times \mathbf{P}|$ at generations 0, 12 and 31. (b) Best measured curl, curl-participation fraction, relative polarization change, and polarization-correlation length as a function of search generation.

Reward improvements are accompanied by local redistributions of curl rather than by qualitatively new textures, consistent with the small reward increments reported above. Whether distinct control histories reach related terminal states requires a state-distance analysis on the archived polarization arrays; we do not claim new texture classes.

## 4.5. Disorder and numerical robustness

Variation between the 20 defect maps (variance of run-best curl about 0.5) far exceeds variation between optimizer seeds on the same map (typically below 0.01), so all comparisons are paired within maps and bootstrap intervals resample maps (Supplementary Note S5). Because Direct has three methods and the other spaces four, the best-of-archive estimator measures the performance of complete search systems rather than a common algorithm effect.

Re-evaluation of selected champions and simple controls at doubled RK4 fidelity reproduces the saved rewards to within $10^{-9}$. The reward uses periodic spatial differences, whereas the dynamics use open-boundary neighbors; the boundary contributes about a fifth of the total curl (Supplementary Note S5), so the reward should not be read as a count of vortices.

Three results are established for the executed implementations. First, in the executed modal comparisons, mutation-based proposals explore higher-complexity controls than the tested learned generative proposers. Second, the implemented genotype spaces, search operators and constraints shape the observed reward and the complexity at which it is attained; the least constrained space reaches the highest reward under the implemented terminal-hold convention. Third, the reward gained by leaving the simplest controls is small. Here OOD means departure from the finite initial observed control set; genetic edits generate control candidates absent from that set. Turning-point counts describe waveform shape complexity, while the Legendre $N_0$ metric in Fig. 6b quantifies distance from the initial controls. A distance relative to a common reference ensemble would enable a cross-space comparison, as described in Supplementary Note S6. Such a common metric is complementary to observing new controls outside the initial set. Transfer between disorder maps was not assessed, and no new texture classes are claimed.

# 5. Discussion

The LOR framework emphasizes that novelty in scientific discovery is not solely a property of a generative model. Statistical generation, constructive operations, functional evaluation, and the information gained from physical feedback together determine which unfamiliar candidates become accessible and useful. Exact recovery of an initial distribution is an appropriate objective for distribution modeling, but is not in itself an objective for discovery. Conversely, constructive exploration may depart markedly from the initial distribution without producing either a physically valid or a valuable result. A reproducible claim of departure from the initial observed controls requires a declared reference set and equivalence criterion, admissible operations, verified physical evaluations and a specified budget. Claims about zero statistical probability additionally require an explicit distribution model.

The FerroSim benchmark puts this distinction into operational form. In the executed modal comparisons, the tested learned generative proposers retain lower-complexity incumbents closer to the initial controls, while genetic variation moves further outside the initial observed ensemble; their genotype spaces shape which additional controls are explored. The VAE-based search of [19] is the limiting case, in which departure from the decoded family is limited by construction. Evolutionary search in the unconstrained sampled space reaches the highest reward, but its additional flexibility includes abrupt and nonzero-endpoint fields that may be difficult to implement. The study shows construction of previously unobserved processing controls and their numerically verified functional gains; it does not claim discovery of new physical laws or texture classes.

## 5.1. Reward–complexity fronts as the measure of discovery

Peak reward is a weak criterion for comparing discovery systems when, as here, the simplest controls already capture nearly all of the attainable function. The informative quantity is the reward–complexity front: how much complexity a space requires for each increment of reward. On this criterion the spaces separate clearly. Modal expansions reach their best rewards through many-turn waveforms, segment and program spaces reach competitive rewards with a fraction of that complexity, and the sampled space leads in reward, including among one-turn controls on most maps, although the turn count does not register its steps and slew. Expressive search and compact solutions are therefore distinct objectives. A practical strategy is to explore broadly for function, then translate the result into the simplest executable procedure that retains it, using the reward–complexity front to decide how much complexity a given gain is worth.

## 5.2. Statistical, functional, and operational geometries

The space of statistical similarity, the space of property-predictive similarity, and the space of operational accessibility describe different relationships among candidates. A reconstructive embedding favors features needed to reproduce observations, while a property-directed embedding favors features informative about the target response. Operational similarity depends on which modifications or physical actions are available and their costs. Even in the same system, these three geometries need not coincide. This provides a motivation for separating candidate generation from property prediction and for validating reachability through execution. Such distinctions should apply to other materials systems, including thermal processing, deposition, chemical synthesis, and microscopy-based manipulation, but their utility must be tested with the relevant physical constraints and evaluators.

The functional improvement obtained with an unconstrained field is not identical to the identification of a transferable experimental operation. Grammar-based programs are interpretable in terms of predefined ramps, holds, reversals, pulses and oscillatory elements; Segments modifies knots and piecewise-linear intervals. These structures may yield operationally convenient solutions, but the present study does not isolate a causal motif, demonstrate its necessity, or establish transfer under a new defect-strength distribution. Further work should test physically constrained direct search, matched operation libraries, and transfer to held-out maps without reoptimization.

## 5.3. Beyond fixed knowledge: LOR(K)

The present study considers discovery in a specified knowledge framework. In a more general scientific setting, new observations may motivate changes to the representation, the structural or dynamical models, the available operation space, or the definition of scientific functionality. An agent may, for example, identify an unanticipated state variable that improves predictions, discover a reusable composite experimental operation, or recognize that current measurements are insufficient to distinguish competing mechanisms. This leads to an evolving formulation in which the LOR roles depend on a knowledge state:

$$K_{n+1} = \mathcal{U}(K_n, D_{n+1}) \tag{8}$$

where $\mathcal{U}$ denotes a knowledge-update procedure. Updating a surrogate within a fixed model class is a relatively restricted form of learning; revising the scientific ontology or extending the available instruments constitutes a stronger change in the knowledge framework. Predictive world models and learned reward models offer complementary tools for the former problem [44, 45]. The distinction between manipulation and measurement is also important: a new manipulation capability may expand physical reachability, whereas a new measurement capability may expand observability or identifiability. Exploration of these extensions, including scientific objective revision and tool development, is beyond the scope of the fixed-knowledge computational benchmark.

## 6. Conclusions

The likelihood–operations–reward (LOR) framework provides a general description of scientific discovery by distinguishing the statistical representation of existing knowledge, the operations through which new candidates become accessible, and the functional objectives used to direct or evaluate exploration. These components play fundamentally different roles: learned distributions describe what is known or statistically plausible, operations determine what can be constructed or transformed, and rewards identify outcomes of interest without themselves constituting a source of structural novelty. Importantly, functional objectives need not be specified in advance; they may emerge from exploration, be recognized retrospectively, or participate in the subsequent refinement of scientific representations. This perspective shifts the emphasis from generating unfamiliar candidates to understanding how new possibilities become accessible, how their functionality is established, and how discoveries can be distinguished from variations of existing knowledge.

We illustrated these principles using the FerroSim model, in which time-dependent electric fields generate history-dependent polarization configurations in a disordered ferroic lattice. By implementing evolutionary exploration in six distinct genotype spaces, we demonstrated that the representation of processing histories and the operations defined within it strongly influence the functional outcomes and complexity of the discovered controls. In the modal representations, mutation-based methods explored further from the initial waveform ensemble than the tested learned generative proposals, while the least constrained direct-waveform representation achieved the highest terminal-curl rewards under the implemented evaluation protocol. At the same time, relatively simple controls recovered most of the observed functionality, with additional waveform complexity providing comparatively modest improvements. These results establish reward–complexity relationships as an important means of characterizing discovery: different representations do not merely produce different maximum rewards, but provide different routes to functional outcomes with substantially different levels of control complexity.

The broader challenge is to extend this framework from the discovery of individual high-performing candidates toward the identification of generalizable scientific principles and experimental capabilities. This requires connecting novelty in candidate space with novelty in physical behavior, determining which discovered operations remain effective across different realizations of a system, and translating computational solutions into experimentally executable procedures. Future developments should also accommodate scientific knowledge that evolves during exploration, including the discovery of previously unrecognized functional objectives, new structural descriptions, and new measurement or manipulation capabilities. In this setting, likelihood models, operation spaces, and reward definitions become components of an adaptive discovery process rather than permanently fixed ingredients. The ultimate objective is to develop systems capable of expanding what can be constructed, observed, understood, and functionally realized.

## Data and code availability

The project repository is available at https://github.com/SergeiVKalinin/FerroNet_Optimization. The executed notebooks for the six genotype spaces, their raw evaluation histories, terminal polarization arrays and environment manifest will be deposited with a persistent identifier on publication.

## Acknowledgments

This work was supported by the Center for 3D Ferroelectric Microelectronics Manufacturing ($3DFeM^2$), an Energy Frontier Research Center funded by the U.S. Department of Energy (DOE), Office of Science, Basic Energy Sciences under Award Number DE-SC0021118.

**Use of AI tools and author contributions:**
OpenAI ChatGPT (GPT-6) was used to assist with scientific writing, editing, analytical scripting, and conceptual figure preparation. All generated material was reviewed and edited by the authors, who take responsibility for the scientific content, numerical results, figures, and citations. S. V. Kalinin conceived the study, developed the likelihood–operations–reward framework, and led manuscript preparation. R. Yu Liu and A. Raghavan contributed to the computational research, analysis, interpretation, and manuscript revision. All authors reviewed and approved the manuscript.

**Conflicts of interest**
There are no conflicts to declare.

# Supplementary Materials

The supplementary information describes the simulator, six control representations, four families of surrogate-guided proposal algorithms, the Direct pure-GA baseline, the actual executed budgets, statistical definitions and validation scope. Complete method-history records and all per-disorder visualizations are available in the executed notebooks; we do not reproduce the full notebook figure gallery here.

**Supplementary Table S1. Complete classification of likelihood, operation, and reward roles across methods.**

| Method | Statistical model | Proposal / action | Selection / goal | Potential novelty | Ref. |
|---|---|---|---|---|---|
| VAE | Learned candidate distribution | Latent sampling, decoding | None inherent | Unseen samples, statistical extrapolation | [21] |
| Class/descriptor CVAE | Conditional distribution | Conditional decoding | Requested condition | New variants or factor combinations | [39] |
| Property CVAE | Inverse property-conditioned model | Conditional decoding | Requested property | New structure–property combinations | [39] |
| Property-supervised VAE | Joint reconstructive/predictive representation | Latent search | Predictive training objective; optional search reward | Function-oriented variation | [33] |
| Diffusion | Learned noisy score | Reverse denoising | None inherent | Statistical or compositional generalization | [22] |
| Conditional diffusion | Conditional score | Conditioned denoising | Prescribed attributes | Withheld combinations | [22, 26] |
| Guided diffusion | Score plus guidance | Modified sampling | External utility gradient | Reward-directed exploration | [26] |
| Flow matching | Learned probability transport | Vector-field integration | Optional guidance | Statistical generalization | [24] |
| Bayesian flow network | Distribution-valued state | Bayesian update/generation steps | Optional conditioning | Unseen configurations | [34] |
| Autoregressive generation | Token/component probabilities | Sequential generation | Optional conditioning | New combinations | [35] |
| Grammar generation | Optional learned distribution | Allowed production rules | Optional | New valid constructions | [29] |

| Method | Statistical model | Proposal / action | Selection / goal | Potential novelty | Ref. |
|---|---|---|---|---|---|
| GA / constrained GA | Implicit proposal bias | Mutation, crossover or permitted edits | Fitness | Constructive novelty | [36] |
| Estimation of distribution | Fitted population distribution | Resampling, refitting | Fitness selection | Adaptive distribution shift | [42] |
| GP–BO | Property posterior | Acquisition optimization | Measured objective | Functional extrapolation | [31] |
| DKL–BO | Learned kernel and property posterior | Acquisition optimization | Measured objective | Function-directed exploration | [37] |
| VAE–BO / LOL-BO | Decoder and property surrogate | Latent search | Bayesian acquisition | Novel functionality within decoder reach | [28] |
| LaMBO | Learned sequence representation and GP | Representation-based search | Multiobjective acquisition | Directed sequence discovery | [40] |
| CbAS / COWBOYS | Generator and oracle/surrogate | Adaptive generation or Bayesian coupling | Property target | Reward-oriented proposals | [25, 28] |
| GA–DKL | Property posterior | Genetic variation | Bayesian acquisition | Constructive and functional novelty | [20] |
| GFlowNet | Learned reward-oriented policy | Sequential construction | Positive terminal utility | Diverse valuable candidates | [38] |
| GFlowNet–DKL | Policy and property posterior | Constructive sampling | Surrogate-derived utility | Diverse functional families | [38, 20] |
| QD / MAP-Elites | Optional model; archive | Variation across descriptors | Quality and coverage | Behavioral diversity | [16] |
| QD–DKL | Property surrogate; archive | Diversity-preserving proposals | Acquisition, quality | Diverse useful solutions | [16, 20] |
| Novelty search | Optional model; archive | Variation | Behavioral novelty | Unfamiliar behaviors | [15] |
| RL / model-based planning | Policy, optional dynamics model | Sequential interventions | Cumulative utility | New policies or procedures | [45] |
| Active learning / BAX | Posterior over target | Measurement selection | Information about target | New evidence | [41] |
| Assembly theory | Construction/reuse descriptors | Formal assembly operations | No inherent property goal | Construction-path analysis | [30] |

## Supplementary Note S1. Scope of the executed computational benchmark.

The shared physical evaluator comprises $20 \times 20$ vector-polarization sites, a historical 19-defect reference map and 19 spatial rearrangements generated with reproducible integer seeds. The six searches use N=20 maps, optimizer seeds 0–2, 64 initial controls, 32 generations and 32 new evaluations per method per generation. The modal spaces employ 32 independent coefficients; Direct uses 900 control samples. The computation runs in QUICK model-training mode but maintains the RK4 oracle and full physical evaluation history. Modal and Direct initial designs are cached across method variants; the Segments and Grammar implementations record separate physical initialization for each method. Refer to Supplementary Table S2 for the complete budget ledger.

All six searches use the same simulator source. They integrate a fourth-order Runge–Kutta model with curvature-controlled subdivisions over 950 time points (900 control samples plus 50 steps at the final sampled field). The scalar reward is the whole-lattice sum of absolute discrete curl of the terminal polarization. The curl diagnostic uses periodic centered spatial differences, although the model dynamics use finite-edge neighbor terms. The reporting therefore includes an interior-curl diagnostic and numerical-validity checks; high curl alone is not a proof of a stable vortex or of experimentally verified topology.

Legendre, Fourier and Spline each compare trained GA–DKL, QD–DKL, continuous GFlowNet–DKL and guided diffusion–DKL proposals. Segments uses GA–DKL, QD–DKL, sequential-edit and denoising-inspired heuristics; the latter two are not trained GFlowNet or diffusion models. Grammar compares simple and full procedure vocabularies under GA–DKL and QD–DKL. Direct uses hard crossover, smooth crossover and mutation-only pure GA, without DKL. These families differ in their mathematical proposal mechanism, not merely in their names.

The experiment records candidate parameters, true rewards, validity flags, evaluation indices, descriptor values and proposer or selection origins. When configured, the texture module independently re-evaluates selected incumbent controls and exports terminal polarization arrays and curl maps. Figures in the main paper are drawn from the executed notebooks and recomputed numerical summaries; the full benchmark can be reproduced from the repository’s notebooks.

## Supplementary Note S2. Exact physical evaluator and numerical conventions

The simulator source is the same in all six searches. The polarization state is an array of two components on a $20 \times 20$ lattice, initialized at zero for a new control. The tetragonal local response uses $\alpha_1 = -1.6,\ \alpha_2 = 12.2,\ \alpha_3 = 40.0$, nearest-neighbor coupling k = 100 and depolarization parameter 0.3; the kinetic coefficient is unity in the embedded parameterization. These numerical constants describe a simplified benchmark model rather than an experimentally fitted material. The applied field is expressed relative to a reference coercive field E_c computed from $\alpha_1$ and $\alpha_2$. The physical parameters follow the simplified FerroSim framework used in earlier studies of processing-history optimization [19, 20].

The simulated time interval is sampled at 950 points with $\Delta t = 4/1199$. A candidate field is rendered at 900 sample points; the final 50 points repeat the last sampled field, i.e. $E_{\mathrm{sim}} = (E_0, \ldots, E_{899}, E_{899}, \ldots, E_{899})$; they are not a field-free relaxation interval if $E_{899} \neq 0$. The RK4 solver subdivides each interval according to an adaptive curvature/field scale and an upper bound on substeps. A sample is marked invalid if integration fails, the response becomes nonfinite or the historical $\|\mathbf{P}\| = 10$ native guard is exceeded. No simulated reward is imputed for an invalid candidate. As an independent sensitivity check, we reevaluated four predefined, nonzero-endpoint Direct initialization controls (indices 3, 4, 6 and 7) across all 20 disorder maps, replacing the final 50 field values by zero while keeping the same RK4 solver. Across 80 paired tests, the median absolute curl change was 0.535, and 72 had a change greater than 0.1. Changes of both signs occurred. This validates the importance of the terminal-field convention for these initial controls, not a new ranking of optimized champions.

The curl reward is the sum of absolute periodic centered spatial curl over the entire 400-site grid. Its interior-only counterpart excludes the outer border. Because the evolution equation uses open-boundary neighbor handling with fixed normalization, the periodic curl computed at boundary sites is a diagnostic choice rather than an exact measure of intersite energy. Figure-based claims of texture distinctness are limited accordingly. The paper’s refinement check compares solver fidelity 1 and 2 for selected reference-map winners; it does not vary the 900-sample waveform discretization independently or establish experimental stability.

## Supplementary Note S3. Six genotype spaces and physical waveform compilation

### S3.1. Endpoint-constrained Legendre expansion

The Legendre search variable x contains 32 free real coordinates, mapped linearly into 36 physical Legendre coefficients $a_n$, $n = 0…35$. The waveform is $E(t)/E_c = \sum_{n=0}^{35} a_n P_n(2t/T - 1)$, with zero field and zero first derivative at both endpoints. The 36 × 32 map is obtained by null-space projection of the four endpoint linear constraints in a normalized Legendre basis; the coordinates are scaled by 100 E_c and are not hard-clipped. Initial controls include zero field, signed smooth pulses across a logarithmic amplitude ladder, several oscillatory references and broad-prior draws. The number of prominent extrema is calculated from the rendered field using relative prominence thresholds of 1%, 2% and 5%, with 2% used for the principal plots.

### S3.2. Endpoint-constrained sine-Fourier expansion

Fourier uses 34 physical sine modes, $E(t)/E_c = \sum_{k=1}^{34} a_k \sin(k\pi t/T)$, and imposes two endpoint-slope constraints to leave 32 independent coordinates. The field is zero at both endpoints by the sine basis. The 34 × 32 coefficient matrix is an orthonormal null-space basis scaled by 100 E_c. Waveforms are rendered on the common control grid and use the same 2%-prominence turn count, peak field and RMS descriptors. Fourier and Legendre share most proposer/surrogate modules but differ in the basis and projection of initial reference control shapes; this is not an identical common initial physical candidate set.

### S3.3. Cubic B-spline expansion

Spline uses 36 physical clamped cubic B-spline coefficients, with the first two and last two set to zero to enforce zero field and zero endpoint slope. Thirty-two free internal coefficients form an orthonormalized basis with time-local support, evaluated on the common 900-point physical grid. Its trained candidate-generation algorithms are the same families as the Fourier/Legendre modal benchmarks. The knots remain fixed during optimization; adaptive knot topology belongs to the separate Segments experiment. This fixed-knot design separates local basis support from explicit changes in waveform topology.

### S3.4. Adaptive piecewise-linear segments

Segments uses 4–16 positive-duration linear intervals, softmax-normalized duration logits and independently adjustable interior knot amplitudes. Endpoint field and initial/final slopes are set to zero by the encoding. The method stores a fixed-width coordinate vector for convenience, but the effective number and positions of linear pieces are variable. Mutation may move knot times, modify amplitudes, add or delete segments, rescale, reverse or restart the waveform. Smooth controls can be approximated but short segments may be unresolved by the 900-point temporal sampling grid; this represents a discretization limitation, not evidence of a new physical timescale.

### S3.5. Programmatic grammar

Grammar encodes 2–12 ordered operations as token records (operation ID, duration, target, amplitude, frequency, decay). The primitive set is ramp, hold, reverse, pulse, ringdown and burst. The simple grammar restricts primitives to ramp/hold/reverse; the full grammar enables all six. The compiler allocates 90% of normalized time to duration-weighted operations between 5% and 95% and appends a closing ramp toward zero field, followed by a brief zero-field tail. Genetic edits include token insertion/deletion, replacement, swaps, parameter modification and global rescaling. Reported primitive counts distinguish the encoded program from the compiled waveform’s number of resolved extrema; these are not interchangeable cost measures.

### S3.6. Direct sampled waveform

Direct treats all 900 sampled electric-field values as freely optimized real coordinates without endpoint field, slew, continuity or amplitude restrictions. The initial archive includes smooth Gaussian pulses, alternating and step-like fields, oscillatory combinations and randomized composite waveforms. Its operators include Gaussian spike addition, step mutation, interval replacement, one- and two-point hard crossover, and blended crossover. Parent selection is a tournament of valid measured rewards. The three compared methods—hard crossover, smooth crossover and mutation-only—do not fit a DKL property model. The genotype can reach control shapes outside the 32-dimensional constrained spans. In addition, because the evaluator holds the last field value during the final 50 simulation steps, nonzero-endpoint Direct controls receive a continuing terminal field that the endpoint-constrained bases do not. The reported full-search advantage therefore combines representation size, terminal-field exposure, relaxed constraints and the pure-GA search procedure.

## Supplementary Note S4. Learning, proposals and acquisition: implemented algorithms

### S4.1. Deep kernel learning for modal control

The modal Surrogate class jointly trains an eight-dimensional neural feature embedding of physically rendered waveforms and a scalar log-amplitude coordinate with an exact Gaussian process on the resulting features. The kernel is an RBF with learned length scales, signal scale and observation noise; model parameters are optimized by marginal likelihood using PyTorch double precision and Cholesky factorization. The predictor returns $\mu(x)$ and $\sigma(x)$. Its upper-confidence-bound acquisition is $A(x) = \mu(x) + \beta\sigma(x), \quad \beta = 2$ in the executed configuration. Model optimization uses the full accumulated valid observation archive, so computational cost can rise strongly with the number of evaluations. The DKL is trained on actual simulator values, not on simulated pseudo-rewards from the proposer.

### S4.2. Shared modal candidate selection

For each generation, the proposer creates a method-specific candidate pool and an independent common-prior pool is drawn. The selection code reserves 24 evaluations for DKL-UCB candidates, four for high-predicted-uncertainty candidates and four for explicitly sampled broad common exploration, divided between simpler and more complex candidates. Candidate de-duplication and finite-prediction checks precede physical evaluation. The common initial archive of 64 controls is physically evaluated once for each map–seed pair and reused by the four modal methods; the repeated history rows are kept to permit method-specific plotting. This shared exploration makes proposal attribution an essential diagnostic and means that a method’s improvement is not automatically caused by its named generator.

### S4.3. Evolutionary GA–DKL and quality-diversity DKL

The modal GA maintains a quality-weighted parent population and proposes children by mutation, recombination and occasional broad restarts. Mutations include heavy-tailed component perturbations and correlated coefficient changes of different scales. QD–DKL maintains an elite archive indexed by behavioral descriptors including resolved waveform turns and signed mean/RMS-related field bins; it samples parents from this archive and applies the same general mutation family. In both cases the proposer returns physical control candidates, which are then ranked using the shared DKL acquisition and subsequently evaluated by the oracle. This is surrogate-assisted candidate generation, not a pure genetic evaluation of every offspring.

### S4.4. Continuous GFlowNet–DKL

The trained modal GFlowNet creates the 32 coordinates in a fixed autoregressive order using a mixture of Student-t conditional policies (three mixture components and four degrees of freedom in the embedded code). A Student-t reference density over the continuous coordinates provides an integrable nonzero-support base measure. The target utility uses an exponential of a bounded tanh transform of the current DKL acquisition score, multiplied by the reference density. Policy and log-normalizer are trained using a trajectory-balance residual; the reverse construction is deterministic coordinate removal in the specified ordering. Trained policies generate candidate coordinates, but the physical oracle, not GFlowNet internal utility, determines accepted reward.

### S4.5. DKL-guided diffusion proposals

The diffusion proposer is a fully connected time-conditional denoiser trained by mean-squared noise-prediction error under a cosine noise schedule, using a mixture of broad-prior and previously observed control coordinates. Reverse DDPM/DDIM sampling generates proposals, with optional gradients of the DKL acquisition through the estimated clean coordinates in late denoising steps. Both the training target and guidance score are internal to the proposer; physical reward is acquired only after independent oracle evaluation. The implementation is a continuous control-search adaptation and should not be described as a direct implementation of sequence-specific LaMBO or a constrained physical diffusion process.

### S4.6. Adaptive Segments/Grammar DKL and inspired heuristics

The adaptive segment and grammar searches use a compact neural-feature Gaussian-process surrogate trained on waveform descriptors by marginal likelihood and evaluated using $\mu + 2\sigma$. In the evaluated campaigns, eight model updates are performed per generation, and 32 controls are selected from a pool of 96 candidates. Segments differs from modal implementations because its sequential-GFlowNet-inspired and denoising-diffusion-inspired operators are heuristic population-editing rules, not policies or denoisers trained by GFlowNet trajectory balance or diffusion noise prediction. Grammar is a two-by-two comparison of simple/full vocabularies and GA/QD search: the full vocabulary’s nominal advantage is not separately controlled for its different initial random programs. The proposal operators and their parameter distributions are defined in the reproducible implementation accompanying the paper.

### S4.7. Direct pure genetic algorithms

Direct uses tournament parent selection with three sampled competitors and produces 32 children per generation. Hard crossover chooses one-point or two-point replacement; smooth crossover blends parents across a short interval near the crossover and inherits the remainder from the second parent; mutation-only uses Gaussian spikes, step offsets and interval replacement without crossover. Genetic mutation also follows some crossover events. Each child is directly measured by the FerroSim oracle, with no GP or DKL acquisition, no constraints/repair of discontinuities, and saved parent-evaluation and operator provenance. Restartable checkpoints preserve RNG state and check a source/configuration fingerprint.

## Supplementary Note S5. Search budgets, statistical estimands and validation

Each representation was evaluated on 20 disorder maps with three independent optimizer seeds. Each method used 64 initial controls followed by 32 generations of 32 evaluations. For the fixed-basis representations, each generation used a pool of 96 method-specific proposals and 32 independent common-prior candidates. Surrogate and generative-model training schedules were held fixed within the reported comparison. Adaptive Segment and Grammar used 96 proposed candidates and eight DKL training steps per generation. The Direct Waveform experiments used no surrogate; all representations employed the same RK4 physical evaluator. Initial control distributions and proposal families were representation-specific.

**Supplementary Table S2. Actual saved evaluation ledger. Method-history observations may replicate the same cached physical initialization; totals exclude cross-transfer and validation evaluations.**

| Representation | Methods / map–seed | Method-history rows | Reported unique calls | Invalid rows |
| --- | --- | --- | --- | --- |
| Legendre | 4 | 261,120 | 249,600 | 20 |
| Fourier | 4 | 261,120 | 249,600 | 61 |
| Spline | 4 | 261,120 | 249,600 | 16 |
| Segments | 4 | 261,120 | 261,120 | 0 |
| Grammar | 4 (2 × 2) | 261,120 | 261,120 | 0 |
| Direct | 3 | 195,840 | 188,160 | 0 |
| Total | 23 | 1,501,440 | 1,459,200 | 97 |

For representation r on disorder d, let $R_{rd}^{*}$ be the maximum valid observed reward across all tested methods and optimizer seeds in the representation. The principal reported estimator is the mean over $D = 20$ disorder maps of R*_{rd}. Its single-turn variant is the maximum observed reward among candidates with at most one prominent rendered-field extremum, with 2%-prominence and the same map-level pooling. Neither is a global optimum or an optimum of a separately constrained search. Paired map differences are $\Delta_d(r, s) = R_{rd}^{*} - R_{sd}^{*}$. Bootstrap intervals are descriptive percentiles from resampling the 20 maps with replacement, preserving within-map comparisons. Repeated optimizer seeds are not treated as independent draws of a new physical disorder sample.

**Supplementary Table S3. Best observed terminal curl and complexity of the winning controls by genotype space. Values are means over 20 paired disorder maps of the best valid reward across methods and seeds; the ≤1-turn column restricts the same archives to controls with at most one prominent turn. Measured simulation outputs, not global optima.**

| Genotype space | Mean best curl | Best ≤1-turn curl | Winner turns |
| --- | --- | --- | --- |
| Direct | 12.69 | 12.46 | 13.8 |
| Legendre | 12.36 | 12.18 | 24.4 |
| Spline | 12.32 | 12.18 | 21.1 |
| Segments | 12.31 | 12.21 | 5.3 |
| Fourier | 12.29 | 12.17 | 29.5 |
| Grammar | 12.25 | 12.22 | 10.7 |

Time-to-target statistics define a threshold relative to the best shared initial valid control within each map–seed and the highest observed reward pooled over methods; 95% and 99% thresholds are therefore relative to the outcome archive, not externally specified physical performance. Methods failing to reach the threshold remain unsuccessful/censored rather than being assigned an artificial evaluation count. Training and proposed-candidate computations are distinct from the physical oracle calls. Predictive DKL calibration is measured on acquisition-selected candidates, so its nominal $1\sigma/2\sigma$ coverage is not an IID held-out calibration test.

Independent high-fidelity validation in the saved notebooks re-evaluates selected best and simple trajectories on the historical reference map under twice the RK4 fidelity. All 12 displayed checks (six representations × two selected controls) were marked valid and their difference magnitudes were of order $10^{-10}$–$10^{-9}$. The tested whole-grid curl includes a boundary term of about 2.3–2.5 for reference rewards of about 11.9–12.0. The numerical checks do not change the 900-point waveform sampling grid and do not prove convergence for every high-field waveform or new boundary conditions.

## Supplementary Note S6. Distance-based measures of departure

Out-of-distribution (OOD) discovery is used here operationally relative to the finite initial observed control ensemble $W_0$, rather than to an unknown probability density on all possible waveforms. Genetic mutation and crossover construct new field histories outside that initial observed set; whether a new control is useful is decided independently by its valid FerroSim reward. Within a genotype space, the magnitude of departure can be quantified in physical waveform coordinates by $d(E, W_0) = \min_{w \in W_0,\, \alpha \in \mathbb{R}} \frac{\|E - \alpha w\|_2}{\max(\|E\|_2, \varepsilon)}$, where $\alpha$ permits an amplitude-rescaled comparison and $\varepsilon$ prevents division by zero. The distance must be interpreted together with the known initial set and a numerical-equivalence tolerance. This metric characterizes departure in waveform shape; the number of prominent turns is a separate complexity descriptor, and novelty of the resulting polarization texture is another distinct question. A candidate absent from $W_0$ is operationally novel even though its probability under an unspecified continuous generative model is not known.

The six searches start from representation-specific initial ensembles, so their archive-relative distances should not be interpreted as estimates of one common probability-support boundary. A common physical-waveform reference set could support an additional cross-space OOD rate, but that is a complementary quantitative analysis, not a prerequisite for the observed genetic construction of controls absent from the initial ensembles. The executed benchmark establishes finite-budget operational departure and verified reward; it does not claim that learned generators have mathematically zero probability of proposing comparable controls.

## Supplementary Note S7. Compact supplementary diagnostics

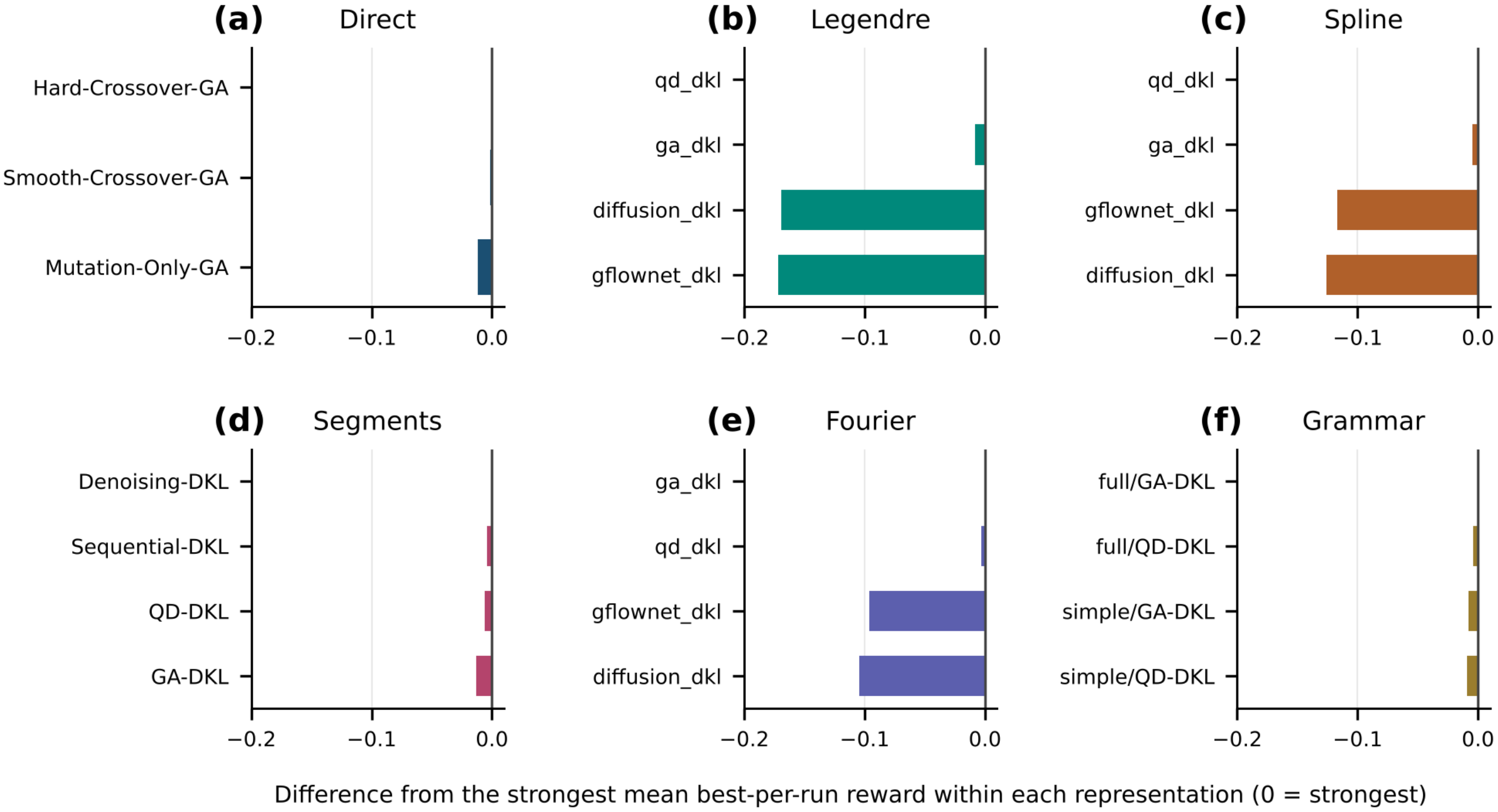

Supplementary Figure S1. Mean best measured curl by method for all six representations. Modal DKL-guided methods, adaptive heuristic variants and Direct pure GA are presented under their exact implementation names; direct cross-family ranking is not implied.

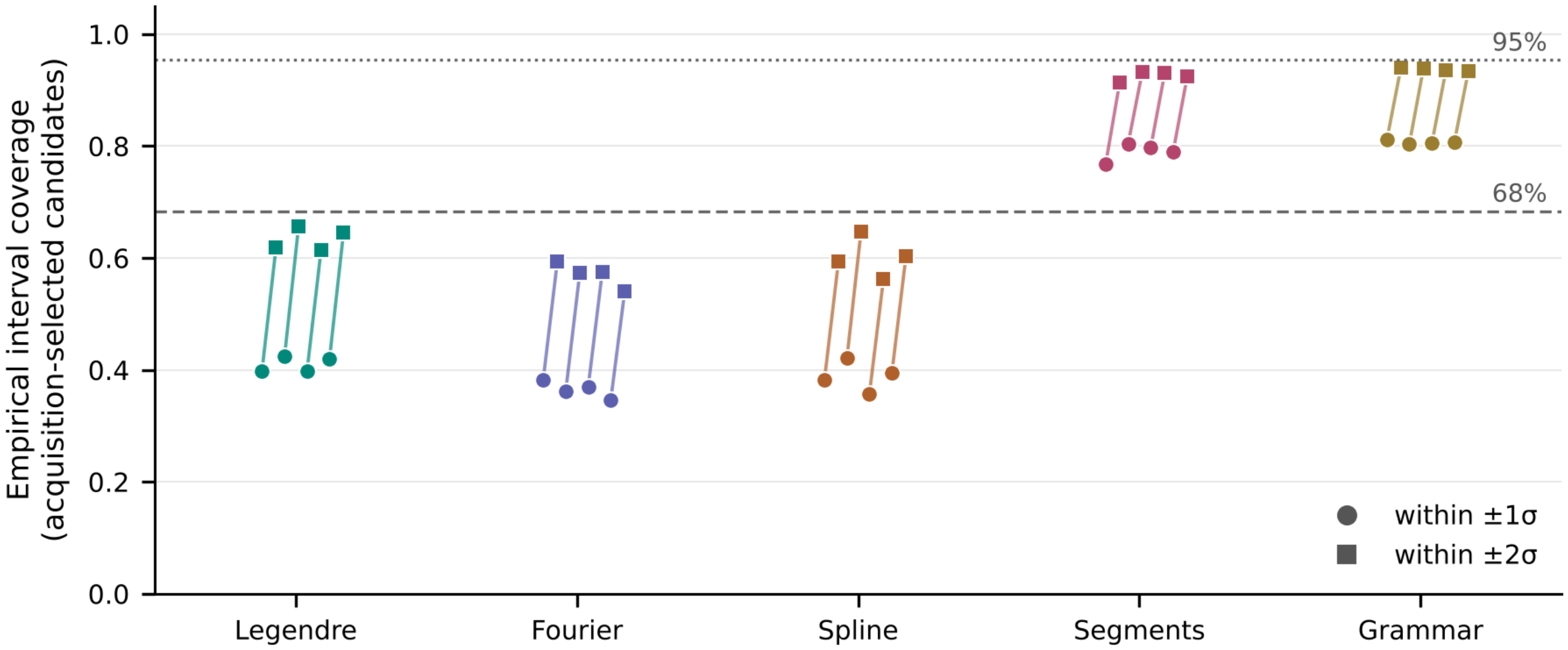

Supplementary Figure S2. Acquisition-selected DKL prediction uncertainty in the five DKL-containing representations. Empirical $1\sigma$ and $2\sigma$ inclusion rates should not be treated as unbiased calibration of a held-out distribution. Direct Waveform has no DKL surrogate.